\documentclass{article}

\PassOptionsToPackage{numbers, compress}{natbib}

\usepackage[preprint]{neurips_2026}
\usepackage{subcaption}

\usepackage[utf8]{inputenc} 
\usepackage[T1]{fontenc}    
\usepackage{hyperref}       
\usepackage{url}            
\usepackage{booktabs}       
\usepackage{amsfonts}       
\usepackage{nicefrac}       
\usepackage{microtype}      
\usepackage{xcolor}         
\usepackage{amsmath}
\usepackage{graphicx}
\usepackage{tabularx}
\usepackage{xltabular}
\usepackage{placeins}

\usepackage{tcolorbox}
\title{What Matters in sEMG-to-Pose Decoding? \\An empirical Study via a Human-governed Recursive Self-Improvement Harness}

\author{%
  Zhaorong Wang \qquad Yifeng Zhang \qquad Xiaoyu Liu \qquad Yiyuan Han\thanks{Corresponding author: \texttt{yiyuan.han@curr-robotics.com}} \\[6pt]
  Current Robotics \\
  Shanghai, China \\
  \texttt{yiyuan.han@curr-robotics.com}
}

\newtcolorbox[auto counter]{finding}[1][]{
    colback=gray!8,        
    colframe=black!60,      
    boxrule=0pt,
    leftrule=2pt,
    arc=0pt,               
    left=6pt, right=6pt,   
    top=5pt, bottom=5pt,   
    before skip=8pt,       
    after skip=8pt,        
    before upper={\textbf{Finding~\thetcbcounter.}~}, 
    #1
}

\begin{document}

\maketitle

\begin{abstract}
Decoding 3D hand pose from wrist surface electromyography (sEMG) offers a promising wearable complement to vision- and glove-based tracking in unconstrained environments for dexterous robotics and mixed reality, yet stateless regression over independent five-second windows without initial pose anchors remains challenging across unseen users and gestures. To map the design space systematically, we conducted 2278 controlled experiments ($\approx 6038$ GPU-hours) on Track~4 of the NeurIPS 2026 EEG/EMG Foundation Challenge using a human-governed recursive self-improvement (RSI) harness. Our empirical study identifies five primary drivers of accuracy: (1)~prioritizing unique user breadth, multi-source diversity, and small ($\pm 1$) circular electrode rolls over window repetition; (2)~pretraining on discrete local spectral prototypes rather than continuous envelopes or cross-modal foundation models; (3)~scaling backbone width proportionally while integrating circular electrode topology and spatial covariance as active main-path or post-projection features ($>5\%$ RMS); (4)~combining user-excluded out-of-fold distillation for single-model generalization with ground-truth-only diversity for ensembles; and (5)~aggregating heterogeneous models via per-coordinate trimmed averaging under pooled, per-user, and per-stage guardrails. Synthesizing these recipes yields \texttt{ENS12}, a 12-network, 732.12M-parameter ensemble reaching $9.098^\circ$ pooled \texttt{Val-User}$^*$ MAE and $14.42^\circ$ subject-averaged MAE (30/162) on the private \texttt{Sealed} test set. Beyond the model itself, orthogonal error decomposition shows that window-level pose offsets account for 65.01\% of MSE, while a 14/15 user overlap in \texttt{Val-User}$^*$ explains the $+5.32^\circ$ local-to-sealed gap---pointing to two priorities for future sEMG decoding: overcoming the stateless offset ceiling via lightweight calibration or stateful context, and enforcing strictly user- and stage-disjoint holdouts under automated exploration.
\end{abstract}

\section{Introduction}
The development of dexterous robotic hands and interaction in mixed reality calls for scalable data collection of human hand movements \citep{qin2022dexmv, wang2024dexcap}. The development of dexterous robotic hands and interaction in mixed reality calls for scalable data collection of human hand movements \citep{qin2022dexmv, wang2024dexcap}. Alongside established optical tracking and motion-capture gloves, wrist surface electromyography (sEMG) offers a promising complementary modality, which can provide a wearable way to estimate hand poses in scenarios where visual joint occlusion or capture  space constraints arise. Meta's emg2pose dataset pairs wrist sEMG with motion-capture recordings and provides a benchmark for predicting 20 hand joint angles as ground truth over five-second windows \citep{salter2024emg2pose}. 

However, reliable generalization in sEMG-to-pose decoding remains challenging. The emg2pose benchmark evaluates this ability in three settings: unseen users (\texttt{User}), unseen gesture stages (\texttt{Stage}), and simultaneously both (\texttt{User\_Stage}) \citep{salter2024emg2pose}. On the data side, differences in anatomy and wristband placement change signal distributions across users and recordings, while discrepancy in gestures stage's coverage introduced additional diversity in their generalization. On the model side, the challenge faces combining temporal, spectral, and spatial information into representations that are predictive across these variations. \citet{salter2024emg2pose} suggested a further difficulty in estimating absolute posture, where the \texttt{regression} without initial reference poses is even harder than \texttt{tracking} with initial poses provided. Track~4 (EMG-to-pose \texttt{regression}) of the NeurIPS 2026 EEG/EMG Foundation Challenge \citep{challenge2026} adopted the \texttt{regression} setting, which aimed at predicting the hand poses from independent five-second sEMG windows without initial poses or cross-window states.

\textbf{What design choices actually matter for stateless sEMG-to-pose decoding, and where do local optimization proxies break down?} To study these questions on Track~4, we used a human-governed recursive self-improvement (RSI) harness to propose and run paired experiments. Researchers set the training and selection rules, and an independent evaluator scored candidate models.

The search began with two baseline models: (1) vemg2pose, released alongside the original emg2pose dataset \citep{salter2024emg2pose}, and (2) EMGFormer-L, which combines a temporal convolutional encoder with a Transformer decoder \citep[v2, Table~4]{xi2026egoemg}. Their reported joint-angle MAEs on the held-out \texttt{User+Stage} split of Meta's emg2pose regression benchmark are $15.8^\circ$ (vemg2pose) and $13.9^\circ$ (EMGFormer), respectively. We explored vemg2pose-style TDS--LSTM variants alongside Transformer-based models, with EMGFormer-L serving as the main backbone.

Across 2278 controlled experiments (approximately 6038 GPU-hours) executed with this human-governed RSI harness, we distilled a concrete set of modeling recipes into \texttt{ENS12}, which is a 12-network, 732.12M-parameter ensemble reaching $9.098^\circ$ pooled \texttt{Val-User}$^*$ MAE locally and $14.42^\circ$ subject-averaged MAE (30/162) on the private \texttt{Sealed} test set. Our main
ﬁndings follow:
\begin{itemize}
    \item \textbf{Data and pretraining:} Expanding unique user breadth, applying small ($\pm 1$) electrode rolls, and pretraining on discrete local spectral prototypes consistently beat window repetition, continuous envelopes, and cross-modal transfer, whereas frozen probes and token effective rank invert fine-tuning rankings.
    \item \textbf{Architecture, supervision, and ensembling:} Proportional width scaling, active ($>5\%$ RMS) circular-ring and spatial-covariance priors, user-excluded out-of-fold distillation paired with ground-truth-only diversity, and guardrail-checked trimmed averaging drive reliable gains over deeper trunks, inactive side branches, and parameter averaging.
    \item \textbf{Error ceiling and validation audit:} Window-level pose offsets account for 65.01\% of \texttt{ENS12}'s MSE (mostly within-placement scatter), and a 14/15 user overlap in \texttt{Val-User}$^*$ explains the $+5.32^\circ$ local-to-sealed gap---underscoring the need for strictly user- and stage-disjoint holdouts.
\end{itemize}

\section{Experimental Setup and Exploration Harness}
\subsection{Task and evaluation}
\label{sec:task}

Track 4 of the NeurIPS 2026 EEG/EMG Foundation Challenge~\cite{challenge2026} formulates sEMG-to-pose decoding as stateless \texttt{regression} over independent five-second windows. For each non-overlapping window $n \in \{1, \dots, N\}$, a model takes 16-channel wrist sEMG sampled at 2~kHz, $X_n \in \mathbb{R}^{16 \times T}$ ($T = 10000$), and predicts 20 hand joint angles $\hat{Y}_n \in \mathbb{R}^{20 \times T}$ in radians against motion-capture ground truth $Y_n$~\cite{salter2024emg2pose}. Models may predict at a lower native frame rate and resample to the 2~kHz evaluation grid, but inference must remain strictly stateless: no initial hand pose is provided, and no state may be carried across windows.

The primary evaluation metric is angular mean absolute error (MAE) in degrees. Across $N$ retained windows, window-pooled MAE is defined as
\begin{equation}
\text{MAE}_{\text{pooled}} = \frac{180}{\pi} \cdot \frac{1}{20NT} \sum_{n=1}^{N} \sum_{j=1}^{20} \sum_{t=1}^{T} \left|\hat{Y}_{n,j,t} - Y_{n,j,t}\right|.
\label{eq:pooled_mae}
\end{equation}
In contrast, subject-averaged MAE computes the MAE for each participant first and then averages equally across participants. While our local model selection used both pooled and subject-averaged MAE across protocol phases (Section~\ref{sec:protocol}), final competition rankings on the sealed test set used subject-averaged MAE. Because stateless \texttt{regression} lacks an initial pose anchor, a model can track relative joint motion accurately while maintaining a constant posture offset throughout a window. To separate these two error sources in our later analysis, we decompose the pooled mean squared error (MSE) of degree residuals $e_{n,j,t} = \frac{180}{\pi}(\hat{Y}_{n,j,t} - Y_{n,j,t})$ using each joint's window mean $\bar{e}_{n,j} = \frac{1}{T}\sum_{t=1}^{T} e_{n,j,t}$:
\begin{equation}
\frac{1}{20NT}\sum_{n,j,t} e_{n,j,t}^2 = \frac{1}{20N}\sum_{n,j} \bar{e}_{n,j}^2 + \frac{1}{20NT}\sum_{n,j,t} (e_{n,j,t} - \bar{e}_{n,j})^2,
\label{eq:mse_decomp}
\end{equation}
where the first term captures window-level offset error and the second captures centered dynamic error.

Table~\ref{tab:splits} summarizes the public data splits and the sealed test set. Appendix~\ref{app:overlap_audit}) details the window-filtering criteria, session counts, and placement overlap for the public data. The official validation split (\texttt{Val-All}) contains 15 users absent from \texttt{Official Train} and is partitioned by gesture stage into \texttt{Val-User} (seen stages) and \texttt{Val-UserStage} (held-out stages). Competition rules permitted using all public splits for final-phase training, while holding out the private \texttt{Sealed} test set of unseen users and unseen stages (including gestures beyond the public 29 stages). In our later protocol phases, \texttt{Pub} and \texttt{Val-UserStage} were admitted into training while all \texttt{Val-User} windows remained strictly excluded. The \texttt{Val-User} evaluation windows were held out throughout the study. However, \texttt{Val-UserStage} contains separate recordings from 14 of the 15 \texttt{Val-User} participants. Thus, we write \texttt{Val-User}$^*$ when the evaluated model was exposed to \texttt{Val-UserStage} during unlabeled pretraining or supervised training, including through an inherited checkpoint. We use unstarred \texttt{Val-User} for models without such exposure. Both scores are computed on the same 8198 evaluation windows.

\begin{table}[t]
\centering
\caption{Data splits and overlap with \texttt{Val-User} in Track~4. Public window counts reflect official filtering; session counts and filtering rules are detailed in Appendix~\ref{app:overlap_audit}.}
\label{tab:splits}
\small
\setlength{\tabcolsep}{4pt}
\begin{tabular}{lrrll}
\toprule
Split & Windows & Users & Gesture stages & Overlap with \texttt{Val-User} \\
\midrule
Official Train & 101,043 & 158 & 23 training & No shared users; all stages shared \\
Pub (stage) & 24,237 & 158 & 6 held-out & No shared users or stages \\
Pub (user) & 12,640 & 20 & 23 training & No shared users; all stages shared \\
Pub-UserStage & 3,144 & 20 & 6 held-out & No shared users or stages \\
\midrule
Val-UserStage & 1,956 & 14 & 6 held-out & 14 of 15 users; no shared stages \\
Val-User & 8,198 & 15 & 23 training & Evaluation only \\
\midrule
Sealed & Hidden & Hidden & Held-out (beyond public 29) & No shared users or stages \\
\bottomrule
\end{tabular}
\end{table}

\subsection{Human-governed RSI harness}
\label{sec:harness}

\begin{figure}[!htbp]
  \centering
  \includegraphics[width=0.85\textwidth]{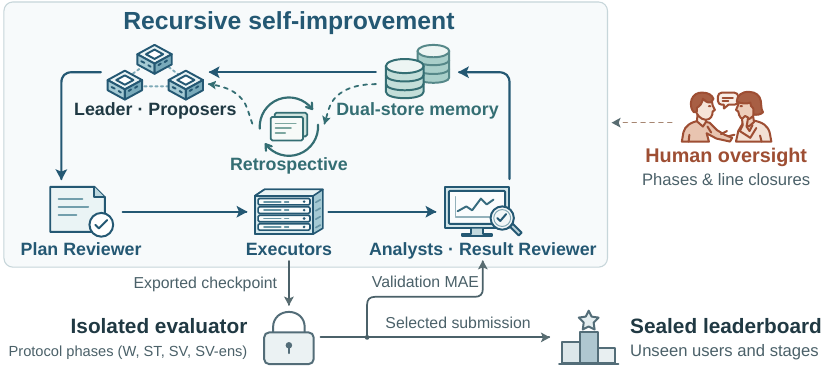}
  \caption{\textbf{Human-governed RSI harness.} Human researchers set the rules for each protocol phase, approved decisions to close major research lines, and maintained system boundaries. Agents plan, run, and review experiments. The \textit{Retrospective} agent uses shared findings to revise role instructions. Across four successive protocol phases, the isolated \textit{Evaluator} selected models using pooled \texttt{Val-All} MAE in \texttt{W}, subject-averaged \texttt{Val-User} MAE in \texttt{ST}, and pooled \texttt{Val-User} or \texttt{Val-User}$^*$ MAE in \texttt{SV} and \texttt{SV-ens} (Table~\ref{tab:phases}). Only \texttt{SV-ens} permits frozen ensembles. The star marks training exposure to \texttt{Val-UserStage}, which includes 14 of the 15 validation users. All reported quantitative results come from the RSI loop.}
  \label{fig:rsi_loop}
\end{figure}

To systematically explore design choices under paired controls, we ran experiments through a human-governed recursive self-improvement (RSI) harness (Figure~\ref{fig:rsi_loop}). Rather than using a single monolithic agent, the harness separates planning, execution, verification, and maintenance across specialized LLM roles: (1) the \textit{Leader} sets research directions, parallel \textit{Proposers} draft experiment specifications grounded in prior results and literature, and the \textit{Plan Reviewer} checks paired controls and compute budgets before dispatch. (2) On the execution side, \textit{Executors} run GPU jobs, \textit{Analysts} perform pre- and post-run diagnostics, the \textit{Result Reviewer} audits causal attribution, and a \textit{Maintainer} resolves infrastructure faults. (3) Candidate scoring sits strictly outside this loop: an independent \textit{Evaluator} has no write access to training code and reloads each exported checkpoint from disk under zero-gradient, source-free inference to score the validation split and gate promotion. (4) Throughout the campaign, \texttt{Human Researchers} governed protocol phases, oversaw major research-line closures, and maintained system boundaries (Section~\ref{sec:protocol}).

Across rounds, roles communicate through a dual-store shared memory that separates domain-general sEMG decoding findings from Track~4-specific operational records, persisting validated conclusions, closed dead ends, counterexamples, and engineering obstacles. A \textit{Retrospective} agent reviews recent rounds and revises role profiles (i.e., \texttt{AGENTS.md}), accumulated guidance (i.e., \texttt{knowledge.md}), and reusable skill files. Subsequent proposals incorporated rules such as checking prerequisites before training and specifying paired controls. Over an 18-day second-generation campaign across four GPU servers, this human-governed harness executed 2278 experiments totaling roughly 6038 GPU-hours, providing the controlled empirical evidence analyzed in Section~\ref{sec:findings}.

\subsection{Protocol Evolution}
\label{sec:protocol}

In addition to autonomous profile updates, the campaign underwent one architectural redesign and four researcher-supervised protocol phases. A first-generation loop produced our Official-Train \texttt{EMGFormer-L} starting checkpoint, but extending it with autonomous budgets, free-form code edits, and multi-host scheduling caused 17 of 18 runs to fail within 12~hours. The second-generation system addressed this by separating proposal, review, execution, and isolated evaluation (Figure~\ref{fig:rsi_loop}).

Across the second-generation campaign, internal selection rules evolved through four phases (Table~\ref{tab:phases} and Appendix~\ref{app:protocol_details}). Transitioning from \texttt{W} and \texttt{ST} to \texttt{SV} admitted \texttt{Pub} and \texttt{Val-UserStage} into training while keeping \texttt{Val-User} held out, shifting local selection from clean \texttt{Val-User} to user-overlapping \texttt{Val-User}$^*$ and making \texttt{Val-UserStage} an in-fit diagnostic. Phase~\texttt{SV-ens} further enabled frozen ensembling under the competition's 3600~s single-A100 inference cap.

\begin{table}[t]
\centering
\caption{Internal protocol phases of the second-generation RSI campaign. All selection metrics use angular MAE ($^\circ$, lower is better). \texttt{Val-User}$^*$ marks models exposed to \texttt{Val-UserStage} during training (14 of 15 validation users).}
\label{tab:phases}
\small
\setlength{\tabcolsep}{4pt}
\begin{tabular}{llll}
\toprule
Phase & Selection metric & Allowed training data & Ensembles \\
\midrule
\texttt{W} & Pooled \texttt{Val-All} & Official Train & No \\
\texttt{ST} & Subject-avg. \texttt{Val-User} & Official Train & No \\
\texttt{SV} & Pooled \texttt{Val-User} / \texttt{Val-User}$^*$ & Train + Pub + Val-UserStage & No \\
\texttt{SV-ens} & Pooled \texttt{Val-User} / \texttt{Val-User}$^*$ & Train + Pub + Val-UserStage & Yes \\
\bottomrule
\end{tabular}
\end{table}

\section{What Works and What Fails in sEMG-to-Pose Decoding}
\label{sec:findings}

\begin{figure}[!htbp]
  \centering
  \includegraphics[width=0.96\linewidth]{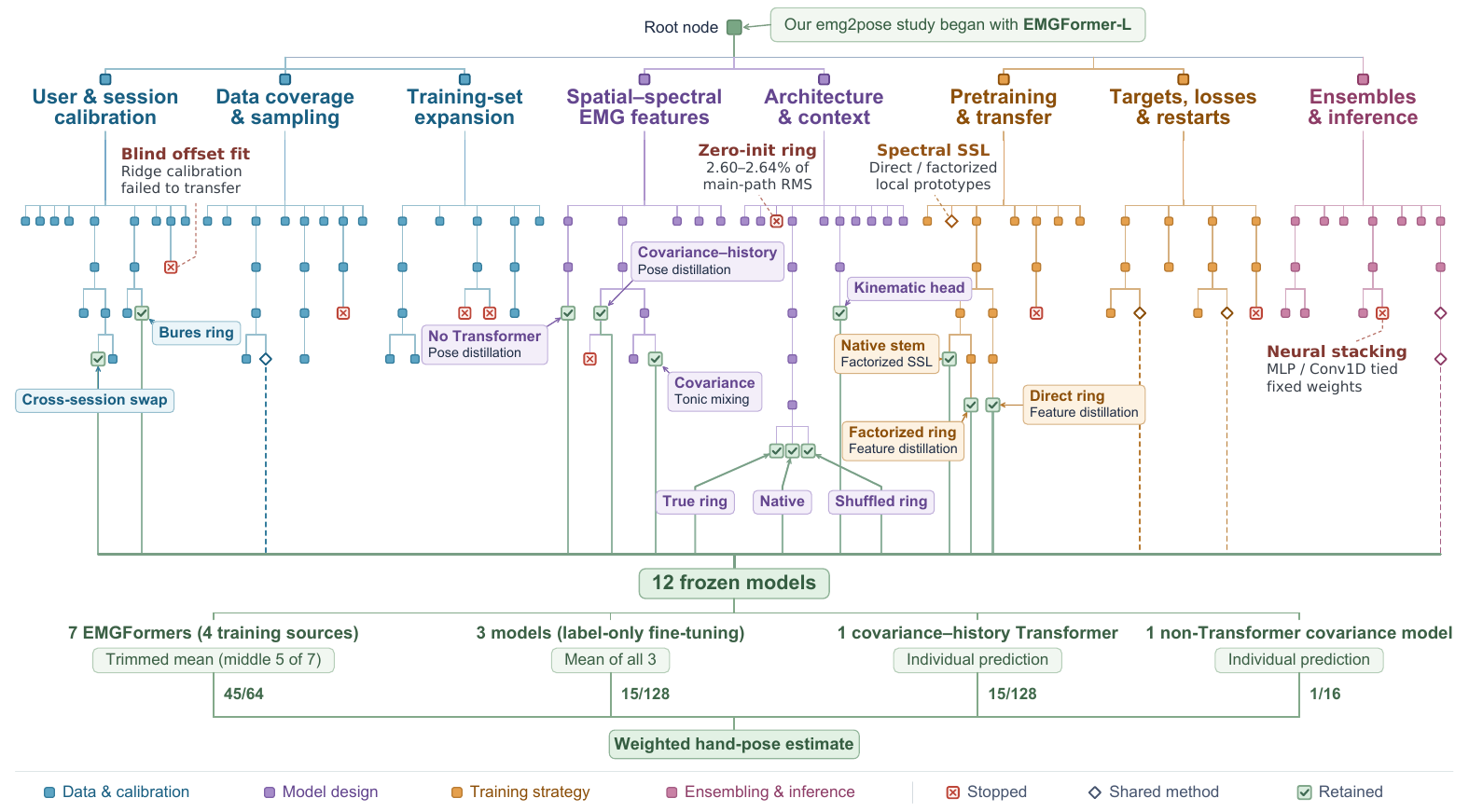}
  \caption{\textbf{Model variants for wrist sEMG-to-pose decoding.} The tree traces eight research branches from the EMGFormer-L baseline. Section~\ref{sec:findings} draws on paired comparisons across these branches to answer five design questions. Crosses mark discontinued approaches, diamonds denote methods shared across experiments, and check marks identify the 12 frozen models selected for \texttt{ENS12}. The ensemble combines the four group predictions using the fixed weights shown.}
  \label{fig:pathway}
\end{figure}

Figure~\ref{fig:pathway} traces the eight branches explored during the RSI campaign's 2,278 runs. The five questions below bring together evidence from paired comparisons across those branches. For example, we combined an architectural change (a circular electrode stem) with feature distillation from a frozen, pretrained front end. Under four-source training, this stem reached $10.348^\circ$ pooled \texttt{Val-User}$^*$ MAE, compared with $10.419^\circ$ for the native stem (Section~\ref{sec:backbone}). Because the training pool changed across protocol phases (Table~\ref{tab:phases}), each comparison identifies its training data and distinguishes clean \texttt{Val-User} scores from user-overlapping \texttt{Val-User}$^*$ scores. Appendix~\ref{app:ablations} gives the full ablations and experiment logs.

\subsection{What data diversity and mixing strategies improve generalization?}
\label{sec:data_mixing}

A central question on the data side is whether performance is limited by total window count or by the diversity of unique users and postures. In a clean Train-only decoupling study on width-doubled EMGFormer, halving the number of unique windows across 142 users increased \texttt{Val-User} MAE by $0.225^\circ$, whereas halving the number of users to 71 at a matched window count increased MAE by $0.378^\circ$ (Table~\ref{tab:data_mixing}). The same pattern held in multi-source training: replacing Official-Train replay slots with \texttt{Pub} windows from 20 additional users lowered \texttt{Val-User}$^*$ MAE (averagely $10.564^\circ \to 10.416^\circ$ on two random seeds). On the augmentation side, small circular electrode rolls ($\pm 1$ channel, matching $\approx 22.5^\circ$ wristband shift) consistently helped ($10.643^\circ \to 10.558^\circ$), whereas larger rolls ($\pm 4$ or full rotation) and time reversal ($+0.872^\circ$ on \texttt{Val-All}, which violates electromechanical delay) degraded MAE.

\begin{finding}
Expanding unique user breadth, multi-source coverage, and small ($\pm 1$) electrode shifts improves generalization more reliably than increasing window repetition, whereas sample reweighting and blind post-hoc offset calibration fail to deliver consistent gains.
\end{finding}

Beyond multi-source sampling, we tested \textit{tonic-posture mixing}. It splits front-end features into window means and dynamic residuals. Also, tonic-posture mixing interpolates tonic means (and mean target poses) with pose-matched, different-user partners from outside \texttt{Val-UserStage}. Crucially, a controlled cosine-restart continuation~\citep{loshchilov2017sgdr} with 78.95k steps separated the gain of mixing from continued training itself. It started from the same initial four-source direct spectral-prototype checkpoint under an identical cosine restart schedule, pure continuation lowered \texttt{Val-User}$^*$ MAE from $10.247^\circ$ to $10.034^\circ$, and adding tonic-posture mixing reduced it further to $9.955^\circ$ (improving 11 of 12 model ancestries overall). However, early short screens without \texttt{Val-UserStage} exposure tied or regressed on clean \texttt{Val-User}, so this gain is verified only in the multi-source regime.

In contrast, the other attempts of data augmentation, including static stage reweighting, optimal-transport sample weights~\citep{peyre2019computational}, crop jitter, and density-ratio selection either failed prerequisite checks or tied matched controls. Likewise, although oracle removal of window-mean offsets lowered multi-source \texttt{Val-User}$^*$ MAE from $10.142^\circ$ to $5.106^\circ$, blind post-hoc offset calibrators (ridge, affine, and MLP heads) and per-user covariance recoloring consistently tied, regressed, or reversed out of fold.
\begin{finding}
Under a matched checkpoint and cosine-restart schedule, cross-user tonic-posture mixing yields gains beyond continued training itself ($-0.079^\circ$ on \texttt{Val-User}$^*$), though these gains were observed only in multi-source training with \texttt{Val-UserStage} exposure.
\end{finding}

\begin{table}[t]
\centering
\caption{Controlled comparisons on user breadth, multi-source mixing, electrode roll, and tonic-posture mixing during cosine-restart continuation. Scores are window-pooled angular MAE ($^\circ$, lower is better).}
\label{tab:data_mixing}
\small
\setlength{\tabcolsep}{4pt}
\begin{tabular}{lllr}
\toprule
Comparison & Training pool & Eval split & MAE ($^\circ$) \\
\midrule
142 users (full windows) & Official Train & \texttt{Val-User} & 11.118 \\
142 users (half windows) & Official Train & \texttt{Val-User} & 11.343 \\
71 users (matched windows) & Official Train & \texttt{Val-User} & 11.496 \\
\midrule
Train replay, no roll & Train + Val-UserStage & \texttt{Val-User}$^*$ & 10.643 \\
Train replay, $\pm 1$ electrode roll & Train + Val-UserStage & \texttt{Val-User}$^*$ & 10.558 \\
Four-source mix, $\pm 1$ roll (seed 43) & Train + Pub + Val-UserStage & \texttt{Val-User}$^*$ & 10.419 \\
\midrule
Direct spectral (selected) & Four-source & \texttt{Val-User}$^*$ & 10.247 \\
+ Pure cosine restart & Four-source & \texttt{Val-User}$^*$ & 10.034 \\
+ Consine restart \& tonic-posture mixing & Four-source & \texttt{Val-User}$^*$ & 9.955 \\
\bottomrule
\end{tabular}
\end{table}

\subsection{What should self-supervised pretraining predict?}
\label{sec:ssl}

Masked self-supervised pretraining (SSL) consistently outperformed training from scratch on wrist sEMG. Predicting masked 5-band log-energy envelopes lowered width-doubled EMGFormer \texttt{Val-User}$^*$ MAE from $10.330^\circ$ (scratch) to $10.049^\circ$ after 160~epochs, before saturating at 280~epochs ($10.039^\circ$). However, replacing continuous envelope targets with \textit{discrete spectral prototypes}—classifying masked time--channel patches into offline K-means clusters of local STFT spectra (either directly or factorized into spectral shape and gain buckets, inspired by SPECTRE)---yielded a clear jump. In a matched four-source short screen (Table~\ref{tab:ssl}), both discrete spectral objectives beat continuous log-envelope SSL and continuous STFT reconstruction ($11.091^\circ$) \citep{weng2025spectre}. Under full four-source supervised training, factorized ($10.243^\circ$) and direct ($10.247^\circ$) spectral prototypes outperformed matched four-source envelope SSL ($10.476^\circ$) and produced five of the seven core members in our final ensemble. By contrast, contextual EMA pretraining reduced centered error but introduced unstable window-level offsets, yielding no consistent \texttt{Val-User} gain at $1.3\text{--}1.6\times$ compute cost.

\begin{finding}
Discrete spectral targets outperformed both continuous targets in the short screen and log-envelope prediction under full fine-tuning. Frozen-probe MAE and token effective rank were unreliable guides to downstream performance in these experiments.
\end{finding}

Interestingly, representation diagnostics after Track~4 showed that standard linear-probe and rank metrics can mislead pretraining selection. When encoders were frozen and evaluated with an MLP probe on Official Train, four-source envelope SSL ($12.915^\circ$) outperformed both direct ($13.049^\circ$) and factorized ($13.215^\circ$) spectral models, which hints the exact opposite of their full fine-tuning ranking. Similarly, adding VICReg~\citep{bardes2022vicreg} to four-source envelope SSL increased token effective rank $18\times$ (from 12.0 to 218.2) yet slightly worsened downstream \texttt{Val-User}$^*$ MAE ($11.084^\circ$ vs.\ $11.032^\circ$).

Finally, we tested whether pretrained cross-modal foundation models transfer to wrist sEMG. Under matched training on Train distillation targets plus \texttt{Val-UserStage}, EEG REVE-Base ($10.520^\circ$ vs.\ $12.706^\circ$ scratch), speech WavLM-Large ($11.024^\circ$ vs.\ $14.314^\circ$), and Zipformer-Large ($10.806^\circ$ vs.\ $10.970^\circ$) all beat their own from-scratch controls, but each trailed matched in-domain pretrained (and for speech, even scratch) EMGFormers (Table~\ref{tab:ssl}) \citep{elouahidi2025reve, chen2022wavlm, yao2024zipformer} . Larger EEG transfer (LaBraM-Huge, 372M) exceeded our 46~h single-host compute cap before reaching competitive accuracy \citep{jiang2024large}.

\begin{finding}
Pretrained EEG and speech foundation models outperform their own from-scratch baselines on wrist sEMG, but remain behind in-domain self-supervised EMGFormers under matched training conditions.
\end{finding}

\begin{table}[t]
\centering
\caption{Controlled comparisons of pretraining targets and cross-modal transfer. All scores are window-pooled \texttt{Val-User}$^*$ MAE ($^\circ$, lower is better); short-screen runs had unlabeled \texttt{Val-UserStage} exposure during SSL only.}
\label{tab:ssl}
\small
\setlength{\tabcolsep}{4pt}
\begin{tabular}{lllr}
\toprule
Model / Pretraining objective & Downstream training pool & Reference / Control & MAE ($^\circ$) \\
\midrule
\multicolumn{4}{l}{\textit{In-domain SSL targets (short screen: 63.2k 4-source SSL + 15.8k Train+Pub GT)}} \\
Continuous STFT MSE & Train + Pub & 4-source env. SSL & 11.091 \\
Masked log-envelope SSL & Train + Pub & Reference & 11.032 \\
Direct spectral prototypes & Train + Pub & 4-source env. SSL & 10.895 \\
Factorized spectral prototypes & Train + Pub & 4-source env. SSL & 10.867 \\
\midrule
\multicolumn{4}{l}{\textit{In-domain SSL targets (full 236.9k 4-source GT)}} \\
Masked log-envelope SSL & Four-source & Reference & 10.476 \\
Direct spectral prototypes & Four-source & 4-source env. SSL & 10.247 \\
Factorized spectral prototypes & Four-source & 4-source env. SSL & 10.243 \\
\midrule
\multicolumn{4}{l}{\textit{Cross-modal transfer (FP32, Train KD + Val-UserStage)}} \\
WavLM-Large (Speech, 312M) & Train KD + Val-UserStage & Scratch: 14.314 & 11.024 \\
Zipformer-Large (Speech, 148M) & Train KD + Val-UserStage & Scratch: 10.970 & 10.806 \\
REVE-Base (EEG, 73M) & Train KD + Val-UserStage & Scratch: 12.706 & 10.520 \\
Width-2 EMGFormer (in-domain) & Train KD + Val-UserStage & Scratch: 10.330 & 10.049 \\
\bottomrule
\end{tabular}
\end{table}

\subsection{How should the backbone be adapted to wrist sEMG?}
\label{sec:backbone}

\paragraph{Capacity.}
Starting from the public EMGFormer-L baseline (16.34M parameters), repairing 539 unpredicted window-edge samples via nearest-valid edge hold immediately lowered \texttt{Val-All} MAE from $12.517^\circ$ to $12.071^\circ$ without retraining. Beyond boundary handling, proportional width doubling that scales the front end to 512 channels and the 8-layer Transformer to $d=768$ (65.16M parameters) consistently improved accuracy. Doubling the width lowered clean \texttt{Val-User} MAE from $10.877^\circ$ to $10.698^\circ$ under Train-only SSL and distillation, and lowered \texttt{Val-User}$^*$ MAE from $10.404^\circ$ to $10.142^\circ$ under multi-source adaptation (mainly by compressing within-placement residual scatter). In contrast, deepening the encoder trunk to 12~layers ($10.140^\circ$ vs.\ $10.116^\circ$) or widening only the feed-forward layers ($10.096^\circ$ vs.\ $10.142^\circ$ at $1.4\times$ compute) yielded no clear gain (Table~\ref{tab:backbone}). Replacing EMGFormer with alternative speech, separation, or recurrent backbones (Conformer~\citep{gulati2020conformer}, TF-Locoformer~\citep{wang2024tflocoformer}, MossFormer2~\citep{zhao2024mossformer2}, BS-RoFormer~\citep{lu2024music}, and pose-feedback TDS--LSTM~\citep{hannun2019sequence, salter2024emg2pose}) or specialized prediction heads (iterative denoising~\citep{ho2020denoising}, VQ~\citep{vandenoord2017neural}, CRPS~\citep{gneiting2007strictly}, and MoE/TTT~\citep{shazeer2017outrageously, sun2024learning}) likewise produced no consistent 5-second MAE improvement over matched controls.
\begin{finding}
Proportional width scaling reduces prediction scatter on wrist sEMG, whereas deepening the trunk, widening only the FFN, or switching to alternative speech and separation backbones yields no consistent 5-second regression gain.
\end{finding}

\paragraph{Electrode structure.}
Wristband electrodes form a closed 16-channel ring, yet naive architectural priors failed silently. Early zero-initialized circular side branches remained nearly inactive ($2.60\text{--}2.64\%$ of main-path RMS; disabling them shifted predictions by $<0.001^\circ$), leaving electrode adjacency untested. Moving periodic circular convolutions ($c \pm 1 \bmod 16$) directly into the main path resolved this: under matched ground-truth training, true electrode order outperformed permuted order ($10.983^\circ$ vs.\ $11.122^\circ$ \texttt{Val-User}$^*$). Although a randomly initialized ring stem initially trailed the SSL-pretrained native stem ($10.558^\circ$), prepending 30k steps of unlabeled feature distillation from the frozen SSL front end closed the gap ($10.348^\circ$ vs.\ $10.419^\circ$ native on four-source envelope training) and later yielded our strongest single model when paired with factorized spectral prototypes ($9.870^\circ$).

\paragraph{Covariance and history.}
Because 16-channel spatial covariance captures cross-muscle synergies, we tested five-band Oracla Approximating Shrinkage - Symmetric Positive-Definite (OAS-SPD) tangent-space covariance features~\citep{chen2010shrinkage, barachant2012multiclass} (680D per 25~ms frame) alongside bidirectional exponential positive-activity history filtering. Replacing raw waveforms with a standalone covariance BiGRU degraded accuracy ($11.826^\circ$ vs.\ $10.617^\circ$ scratch native \texttt{Val-User}$^*$), since 300~ms pooling discards burst timing and polarity. Instead, fusing covariance and history through an active side branch \textit{after} the 768D input projection ($29.07\%$ of main-path RMS) lowered \texttt{Val-User}$^*$ MAE from $10.049^\circ$ to $9.932^\circ$, with component ablations showing that covariance accounted for 83\% of the gain ($9.952^\circ$ covariance-only) while history filtering reduced centered dynamic error ($10.035^\circ$ history-only; Table~\ref{tab:backbone}). Across all architectural branches, repeated silent failures established a practical engineering threshold: side modules must exceed 5\% of main-path RMS with a measurable branch-off shift before architectural conclusions are valid.

\begin{finding}
Domain priors such as circular electrode adjacency and spatial covariance fail silently when attached as inactive zero-initialized side branches ($<5\%$ main-path RMS); they improve accuracy only when placed in the main path (with feature distillation) or fused actively post-projection alongside raw waveform features.
\end{finding}

\begin{table}[t]
\centering
\caption{Controlled ablations on backbone scaling, 16-electrode ring topology, and post-projection covariance--history fusion. Scores are window-pooled angular MAE ($^\circ$, lower is better).}
\label{tab:backbone}
\small
\setlength{\tabcolsep}{4pt}
\begin{tabular}{lllr}
\toprule
Modification / Variant & Training pool & Eval split & MAE ($^\circ$) \\
\midrule
\multicolumn{4}{l}{\textit{Backbone capacity}} \\
Width-1 (16.3M) / Width-2 (65.2M) & Official Train (SSL+KD) & \texttt{Val-User} & 10.877 / 10.698 \\
Width-2 (8L) / Deepened (12L, 93.5M) & Train KD + Val-UserStage & \texttt{Val-User}$^*$ & 10.116 / 10.140 \\
Width-2 / FFN-widened (117.3M) & Train KD + Val-UserStage & \texttt{Val-User}$^*$ & 10.142 / 10.096 \\
\midrule
\multicolumn{4}{l}{\textit{16-electrode circular ring stem}} \\
Main-path ring (rand. init): permuted / true & Train + Val-UserStage GT & \texttt{Val-User}$^*$ & 11.122 / 10.983 \\
Native env. / Feature-distilled ring & Four-source GT & \texttt{Val-User}$^*$ & 10.419 / 10.348 \\
\midrule
\multicolumn{4}{l}{\textit{Spatial covariance and history fusion}} \\
Scratch native / Pure-covariance BiGRU & Train KD + Val-UserStage & \texttt{Val-User}$^*$ & 10.617 / 11.826 \\
Width-2 env. SSL baseline & Train KD + Val-UserStage & \texttt{Val-User}$^*$ & 10.049 \\
+ History-only / + Covariance-only & Train KD + Val-UserStage & \texttt{Val-User}$^*$ & 10.035 / 9.952 \\
+ Full post-projection covariance--history & Train KD + Val-UserStage & \texttt{Val-User}$^*$ & 9.932 \\
\bottomrule
\end{tabular}
\end{table}

\subsection{Should models learn only from ground-truth poses?}
\label{sec:supervision}

Training directly on motion-capture ground truth causes models to memorize user- and recording-specific resting offsets: ground-truth-only (GT-only) runs fit training window-level offsets down to $2.33^\circ$ MAE while raising validation offset MAE by $0.46^\circ\text{--}0.62^\circ$ over distilled counterparts. Adding frozen-teacher knowledge distillation (KD)~\citep{hinton2015distilling}---blending ground-truth and frozen-teacher $L_1$ targets on both joint angles and 25~ms differences---substantially mitigated this overfitting. On clean Official-Train runs with envelope-pretrained width-1 EMGFormer, KD ($w=0.8$) lowered \texttt{Val-User} MAE from $11.628^\circ$ to $10.952^\circ$ ($-0.677^\circ$, improving all 15/15 held-out users; Table~\ref{tab:supervision}). Notably, teacher quality did not monotonically predict student accuracy: distilling from a stronger width-2 teacher worsened student \texttt{Val-User} MAE by $+0.131^\circ$ (only 2/15 users improved), whereas using a user-excluded out-of-fold (OOF) teacher beat a frequency-matched same-user teacher by $-0.459^\circ$ ($11.238^\circ$ vs.\ $11.697^\circ$, 13/15 users), confirming that generalization in the teacher's targets matters more than its raw training fit.

Alternative supervision and invariance objectives failed to beat standard $L_1$ plus KD. Non-$L_1$ and tail-weighted losses (1D Wasserstein-1~\citep{peyre2019computational}, segment-mean $L_1$, HL-Gauss~\citep{imani2018improving}, and inter-finger losses) consistently tied or degraded overall MAE, because nearly half of all target joint angles lie in $0^\circ\text{--}30^\circ$. Likewise, conditional user-adversarial training (GRL)~\citep{ganin2016domain} suffered gradient collapse and regressed by $+0.701^\circ\text{--}+1.048^\circ$ on \texttt{Val-User}$^*$, while cross-user gradient alignment tied random pairing.

Crucially, however, GT-only models remained valuable for ensembling. Because they do not inherit the teacher's systematic biases, they provide complementary error cancellation. In a controlled $2\times 2$ pairing test on Train plus \texttt{Val-UserStage}, cross-teacher pairs averaged $9.890^\circ$ \texttt{Val-User}$^*$ MAE versus $10.025^\circ$ for same-teacher pairs ($-0.135^\circ$, 15/15 users). Adding GT-only models to an early 8-model distilled ensemble ($9.961^\circ$) likewise lowered \texttt{Val-User}$^*$ MAE to $9.732^\circ$ ($-0.229^\circ$) before saturating once both supervision ancestries were represented.

\begin{finding}
For single models, frozen-teacher distillation---especially from user-excluded out-of-fold teachers---curbs resting-offset memorization and consistently outperforms ground-truth-only supervision. For ensembles, however, retaining ground-truth-only models provides essential supervision diversity for error cancellation.
\end{finding}

\begin{table}[t]
\centering
\caption{Controlled comparisons of supervision objectives, teacher selection, and cross-ancestry ensembling. Scores are window-pooled angular MAE ($^\circ$, lower is better); per-user win counts are shown in parentheses.}
\label{tab:supervision}
\small
\setlength{\tabcolsep}{4pt}
\resizebox{\textwidth}{!}{%
\begin{tabular}{lllr}
\toprule
Comparison & Training pool & Eval split & MAE ($^\circ$) \\
\midrule
\multicolumn{4}{l}{\textit{Single-model supervision \& teacher choice}} \\
Width-1 env. SSL: GT-only / Frozen-teacher KD ($w=0.8$) & Official Train & \texttt{Val-User} & 11.628 / 10.952 (15/15) \\
Same-user teacher / User-excluded OOF teacher & Official Train & \texttt{Val-User} & 11.697 / 11.238 (13/15) \\
Starting teacher / Stronger width-2 teacher & Official Train & \texttt{Val-User} & 11.416 / 11.546 (2/15) \\
\midrule
\multicolumn{4}{l}{\textit{Cross-ancestry ensembling}} \\
Same-teacher pairs / Cross-teacher pairs ($2\times 2$) & Train + Val-UserStage & \texttt{Val-User}$^*$ & 10.025 / 9.890 (15/15) \\
Early 8-model distilled / + GT-only pair ($1/2$ share) & Train + Val-UserStage & \texttt{Val-User}$^*$ & 9.961 / 9.732 \\
\bottomrule
\end{tabular}%
}
\end{table}

\subsection{How should models be selected and combined in an ensemble?}
\label{sec:ensembling}

Under $L_1$ angular MAE, convex prediction averaging with non-negative weights $\sum_m w_m = 1$ satisfies $L_{\text{blend}} = \sum_m w_m L_m - C$, where $C \ge 0$ measures opposite-sign error cancellation at the same joint and time step (Appendix~\ref{app:l1_cancel}). Consequently, a member's value depends on balancing its standalone error $L_m$ against the cancellation $C$ it adds. Heterogeneous members with weaker standalone scores can still protect specific regimes: although the standalone non-Transformer covariance model scored $10.963^\circ$ \texttt{Val-User}$^*$ MAE, dropping it from the final ensemble lowered pooled MAE by $0.002^\circ$ while degrading two gesture stages by $>0.05^\circ$ ($+0.054^\circ$ and $+0.053^\circ$), justifying its retention. Conversely, adding weak external checkpoints such as frozen NeuroRVQ ($11.985^\circ$ \texttt{Val-User}) degraded ensemble \texttt{Val-User}$^*$ MAE by $+0.005^\circ\text{--}+0.200^\circ$ because their standalone deficit outweighed error cancellation \citep{barmpas2025neurorvq}.

How predictions are combined mattered as much as roster choice (Table~\ref{tab:ensembling}). Within the 7-member core group, per-coordinate trimmed averaging (\texttt{Trim}$_1$, dropping the highest and lowest prediction at each joint and time step) outperformed plain averaging on the exact same 12-model roster ($9.098^\circ$ vs.\ $9.113^\circ$ \texttt{Val-User}$^*$) and avoided a $+0.055^\circ$ regression on the gesture stage \texttt{FingerAbductionSeries}. By contrast, parameter averaging (Model Soup / SWA)~\citep{wortsman2022model, izmailov2018averaging} blunted dynamic waveforms and consistently trailed prediction averaging across both Train-only ($+0.039^\circ\text{--}+0.150^\circ$ \texttt{Val-User}) and multi-source ($10.126^\circ$ vs.\ $10.115^\circ$ \texttt{Val-User}$^*$) runs. Learned stacking and gating without shared out-of-fold predictions likewise failed: static gating improved Train holdout MAE by $-0.124^\circ$ but flipped to $+0.005^\circ$ on \texttt{Val-User}$^*$ due to Train--Validation rank reversal, while neural gates (MLP and Conv1D) tied fixed weights.

Finally, selecting or pruning members by pooled \texttt{Val-User}$^*$ MAE alone masked severe regressions on underrepresented subjects and stages. For instance, an aggressive 12-model prune improved pooled \texttt{Val-User}$^*$ MAE by $-0.007^\circ$ ($9.149^\circ \to 9.143^\circ$) yet worsened unexposed User~127 by $+0.096^\circ$ (Table~\ref{tab:ensembling}). Enforcing a three-tier guardrail, which required any swap or prune to stay within $+0.010^\circ$ pooled, $+0.05^\circ$ on the worst user, and $+0.05^\circ$ on the worst training stage, alongside the 3600~s single-A100 inference cap was essential for reliable pruning.

\begin{finding}
Under $L_1$ angular error, ensemble gains are governed by opposite-sign error cancellation rather than standalone accuracy alone. Per-coordinate trimmed prediction averaging paired with pooled, per-user, and per-stage guardrails outperforms plain averaging, parameter averaging (Model Soup), and non-OOF stacking.
\end{finding}

\begin{table}[t]
\centering
\caption{Controlled comparisons of ensemble aggregation, stacking, and guardrail-based pruning. Scores are window-pooled angular MAE ($^\circ$, lower is better) on \texttt{Val-User}$^*$ unless \texttt{Val-User} is noted.}
\label{tab:ensembling}
\small
\setlength{\tabcolsep}{4pt}
\resizebox{\textwidth}{!}{%
\begin{tabular}{lllr}
\toprule
Comparison & Reference / Control & Eval split & Outcome / $\Delta$MAE ($^\circ$) \\
\midrule
\multicolumn{4}{l}{\textit{Combination methods}} \\
7-member core \texttt{Trim}$_1$ vs.\ plain mean & Fixed 12-model roster ($9.098^\circ$) & \texttt{Val-User}$^*$ & Plain mean $+0.014^\circ$ (stage $+0.055^\circ$) \\
Model Soup (5-seed / 10-snapshot) & Prediction averaging & \texttt{Val-User} / \texttt{Val-User}$^*$ & $+0.039^\circ\text{--}+0.150^\circ$ / $+0.011^\circ$ \\
Static gating (no shared OOF) & Fixed-weight blend ($9.403^\circ$) & Train $\to$ \texttt{Val-User}$^*$ & $-0.124^\circ$ Train $\to$ $+0.005^\circ$ Val \\
\midrule
\multicolumn{4}{l}{\textit{Member retention \& pruning guardrails}} \\
Drop non-Transformer covariance & Final 12-model ($9.098^\circ$) & \texttt{Val-User}$^*$ & $-0.002^\circ$ pooled; $>+0.05^\circ$ on 2 stages \\
12-model prune (rejected) & 16-model blend ($9.149^\circ$) & \texttt{Val-User}$^*$ & $-0.007^\circ$ pooled; $+0.096^\circ$ on User~127 \\
\bottomrule
\end{tabular}%
}
\end{table}

\section{ENS12: 12-Network 732M-Parameter Ensemble Model}
\label{sec:ens12}

\subsection{Optimization trajectory and final architecture}
\label{sec:ens12_arch}

\begin{figure}[!htbp]
  \centering
  \includegraphics[width=0.8\linewidth]{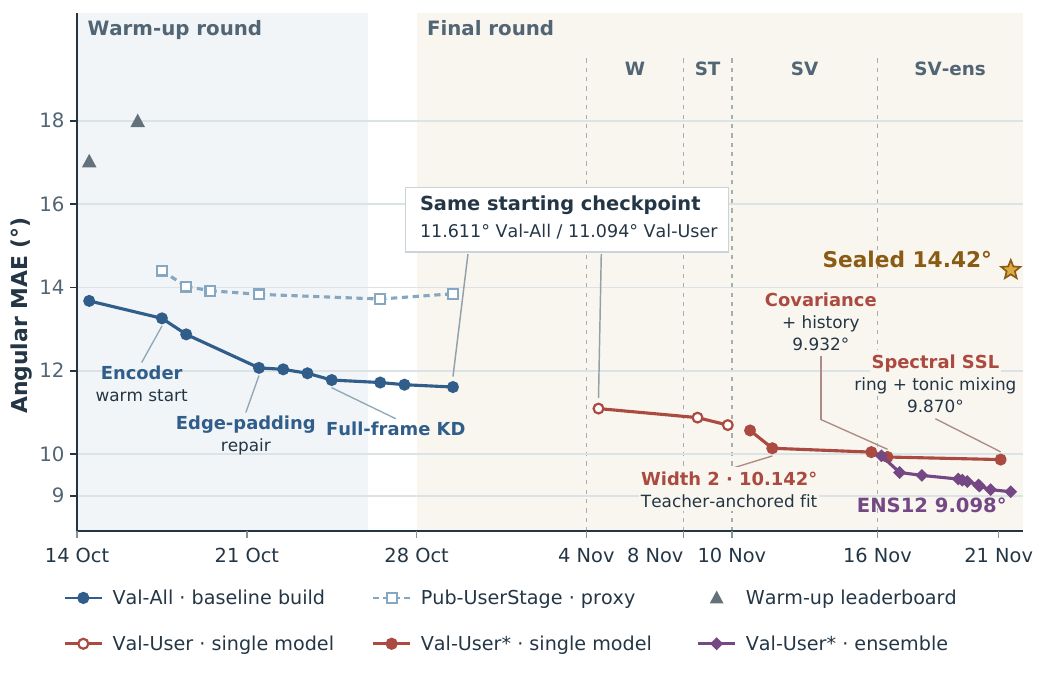}
  \caption{\textbf{Optimization history of wrist sEMG-to-pose decoding.} Labels on the blue and red curves identify selected model configurations. KD denotes knowledge distillation and SSL denotes self-supervised learning. Shading marks the competition rounds. The dashed lines mark the starts of the four protocol phases in Table~\ref{tab:phases}. Within each phase, checkpoint placement indicates order. The single-model curve breaks on 10 November when \texttt{Val-UserStage} became available for training. Later checkpoints shown had training exposure to 14 of the 15 validation users and report window-pooled \texttt{Val-User}$^*$ MAE. The gold star marks the sealed test score, averaged equally across subjects.}
  \label{fig:trajectory}
\end{figure}

Figure~\ref{fig:trajectory} tracks selected checkpoints from the first warm-up model to the final submission. The first warm-up model scored $13.678^\circ$ pooled \texttt{Val-All} MAE, and the early encoder warm start reached $13.260^\circ$. The subsequent Official-Train build began with public EMGFormer-L weights at $12.517^\circ$. Edge-padding repair reduced MAE to $12.071^\circ$, and full-frame ensemble distillation brought it to $11.779^\circ$. The final checkpoint from this build scored $11.611^\circ$ on \texttt{Val-All}. Reevaluating that checkpoint at the start of Phase~\texttt{W} on 4 November gave $11.094^\circ$ pooled MAE on \texttt{Val-User}. With Official Train alone, the width-1 and width-2 models reached $10.877^\circ$ and $10.698^\circ$ pooled \texttt{Val-User} MAE, respectively. Phase~\texttt{ST} used the equal-weight subject average for promotion.

From Phase~\texttt{SV}, models could use \texttt{Pub} and \texttt{Val-UserStage} during training. The width-2 model adapted using frozen-teacher targets on Official Train and ground-truth labels from \texttt{Val-UserStage}, reaching $10.142^\circ$ pooled \texttt{Val-User}$^*$ MAE. Single-model work continued during \texttt{SV-ens}. Fusing covariance and activity history after the input projection reached $9.932^\circ$ using the same two data sources. A separate four-source model combined factorized spectral-prototype pretraining, a feature-distilled ring stem and tonic-posture mixing. It reached $9.870^\circ$, the lowest standalone MAE among the 12 submitted members. Over the same phase, the eight-model distilled ensemble scored $9.961^\circ$ and the final \texttt{ENS12} scored $9.098^\circ$. Appendix Figure~\ref{fig:ens_breakdown} shows the intermediate checkpoints for both the single-model and ensemble series.

Appendix~\ref{app:ens12_roster} lists the 12 members of \texttt{ENS12} (732.12M total parameters). As shown in Figure~\ref{fig:pathway}, the final ensemble combines 12 frozen networks---11 width-doubled EMGFormer variants and 1 non-Transformer covariance model---into four fixed-weight groups: a 7-member core $\mathcal{P}_-$ of four-source EMGFormers (spanning factorized/direct spectral-prototype, ring-stem, covariance, kinematic-head, Bures-ring~\citep{bhatia2019bures}, and cross-session-swap variants), the plain average $\overline{Y}_{\text{label}}$ of three label-only fine-tuned models (native, true-ring, and shuffled-ring), the short-tuned covariance--history Transformer $Y_{HC}$, and the standalone non-Transformer covariance model $Y_{PHF}$:
\begin{equation}
\hat{Y}(x) = \frac{45}{64}\,\mathrm{Trim}_1(\mathcal{P}_-(x)) + \frac{15}{128}\,\overline{Y}_{\text{label}}(x) + \frac{15}{128}\,Y_{HC}(x) + \frac{1}{16}\,Y_{PHF}(x),
\label{eq:ens12}
\end{equation}
where $\mathrm{Trim}_1$ drops the highest and lowest of the seven core predictions at each joint and time step and averages the middle five. In Eq.~(\ref{eq:ens12}), $Y_{\mathrm{PHF}}$ contributes a fixed weight of $1/16$ at every joint and time step. Its inclusion was motivated by the stage-specific regressions observed when the model was removed from an earlier ensemble (Section~\ref{sec:ensembling}). To meet Track~4's 3600~s single-A100 inference budget over 40021 test windows without accuracy loss, we hoisted the identical OAS-SPD covariance front end into a single shared pass across all three covariance members. It optimized the execution with controlling the float point by running backbones in TF32 while keeping resampling and $\mathrm{Trim}_1$ aggregation in FP32. This cut 12-model inference time by $2.04\times$ on an RTX~5090 (105.07~s over \texttt{Val-All}), projecting well within the A100 cap (Appendix~\ref{app:inference}).

Table~\ref{tab:results} compares our starting baseline, strongest single member, \texttt{ENS12}, and sealed-leaderboard references. On local validation, \texttt{ENS12} reached $9.098^\circ$ pooled \texttt{Val-User}$^*$ MAE, improving by $0.772^\circ$ over its best standalone member ($9.870^\circ$). On the private \texttt{Sealed} test set (scored by equal-weight subject-averaged MAE on unseen users and unseen stages), \texttt{ENS12} achieved $14.42^\circ$ and ranked 30 of 162, $0.64^\circ$ behind fifth place ($13.78^\circ$) and $0.88^\circ$ behind first place ($13.54^\circ$). Crucially, because \texttt{ENS12} trained on \texttt{Val-UserStage} (covering 14 of 15 validation users), the $1.996^\circ$ drop from $11.094^\circ$ (\texttt{Val-User}) to $9.098^\circ$ (\texttt{Val-User}$^*$) crosses training regimes rather than measuring unseen-user generalization---a gap we diagnose next.

\begin{table}[t]
\centering
\caption{Summary of key competition results (angular MAE in degrees, lower is better: window-pooled on validation splits; equal-weight subject-averaged on \texttt{Sealed}). Complete baselines and milestones appear in Appendix~\ref{app:ens12}.}
\label{tab:results}
\small
\setlength{\tabcolsep}{4pt}
\resizebox{\textwidth}{!}{%
\begin{tabular}{llrrrr}
\toprule
Model / Entry & Training pool & \texttt{Val-All} & \texttt{Val-User} & \texttt{Val-UserStage} & \texttt{Sealed}$^\ddagger$ \\
\midrule
Starting model (EMGFormer-L) & Official Train & 11.611 & 11.094 & 13.775 & -- \\
Best single member (spectral ring) & Train + Pub + Val-UserStage & 8.391$^\dagger$ & 9.870$^*$ & 2.191$^\dagger$ & -- \\
\textbf{ENS12 (final 12-model ensemble)} & Train + Pub + Val-UserStage & \textbf{7.726}$^\dagger$ & \textbf{9.098}$^*$ & \textbf{1.976}$^\dagger$ & \textbf{14.42} \\
\midrule
5th-place entry~\cite{challenge2026} & Competition allowed & -- & -- & -- & 13.78 \\
1st-place entry~\cite{challenge2026} & Competition allowed & -- & -- & -- & 13.54 \\
\bottomrule
\end{tabular}%
}
\vspace{2pt}
\raggedright\footnotesize
$^*$Pooled \texttt{Val-User} MAE after \texttt{Val-UserStage} training exposure (14 of 15 validation users). $^\dagger$In-fit \texttt{Val-UserStage} scores and \texttt{Val-All} averages containing them. $^\ddagger$Equal-weight subject-averaged MAE on unseen users and unseen stages.
\end{table}

\subsection{Error analysis and validation reliability}
\label{sec:error_analysis}

\begin{figure}[!htbp]
  \centering
  \includegraphics[width=\textwidth]{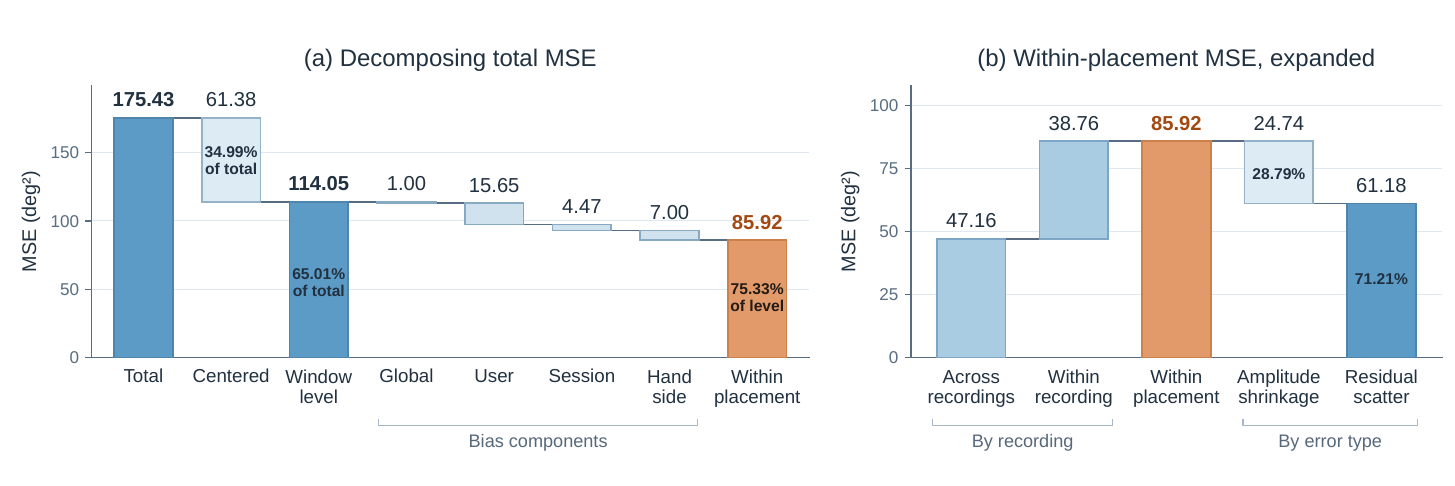}
  \caption{\textbf{Orthogonal decomposition of \texttt{ENS12} angular MSE on \texttt{Val-User}$^*$.} Values are in $\mathrm{deg}^2$, pooled over 8,198 five-second windows. (a)~Window-mean pose offsets account for 65.01\% of total MSE ($114.05$ of $175.43$). Of this offset MSE, 75.33\% ($85.92$) arises within wristband placements, defined by session and hand side. (b)~Each side of the orange bar independently partitions the same $85.92$ subtotal. The left pair splits it by recording ($47.16$ across recordings $+$ $38.76$ within recordings). The right pair splits it by error type ($24.74$ amplitude shrinkage $+$ $61.18$ residual scatter).}
  \label{fig:error_decomp}
\end{figure}

On \texttt{Val-User}$^*$, window-mean pose offsets accounted for 65.01\% of the total angular MSE of \texttt{ENS12}, and centered trajectory error accounted for the remaining 34.99\% (Figure~\ref{fig:error_decomp}a). Of the offset MSE, 75.33\% arose within wristband placements. Of this within-placement component, 28.79\% reflected attenuation of predicted posture variation relative to the measured variation, and 71.21\% was residual scatter around the fitted relationship (Figure~\ref{fig:error_decomp}b and Appendix~\ref{app:mse_decomp}). Separate comparisons showed that widening the backbone and ensembling reduced within-placement scatter. Blind post-hoc offset calibrators gave inconsistent gains on held-out data (Section~\ref{sec:data_mixing} and Table~\ref{tab:app_data_neg}).

This error profile also clarifies the $+5.32^\circ$ gap between \texttt{ENS12}'s local validation score ($9.098^\circ$ pooled \texttt{Val-User}$^*$) and its private test score ($14.42^\circ$ subject-averaged \texttt{Sealed}). Three compounding factors separate the two numbers:
\begin{enumerate}
    \item \textbf{User and placement overlap:} Admitting \texttt{Val-UserStage} into multi-source training exposed models to 14 of the 15 validation users (94.56\% placement match). Consequently, \texttt{Val-User}$^*$ largely measured within-user adaptation across stages rather than unseen-user generalization. Tellingly, on the sole unexposed validation subject (User~127), multi-source adaptation and ensembling did not track the pooled drop, rebounding by $+0.293^\circ$ relative to clean Official-Train baselines.
    \item \textbf{Double distribution shift:} While \texttt{Val-User}$^*$ evaluates seen gesture stages on mostly seen users, \texttt{Sealed} evaluates unseen users performing unseen gesture stages simultaneously, amplifying both cross-user offset shift and out-of-distribution dynamic error.
    \item \textbf{Metric aggregation:} Local validation reports window-pooled MAE, whereas \texttt{Sealed} reports equal-weight subject-averaged MAE, giving harder, underrepresented subjects greater weight.
\end{enumerate}

From Phase~\texttt{SV}, researchers allowed training on \texttt{Val-UserStage}. The resulting user overlap meant that selecting models by pooled \texttt{Val-User}$^*$ MAE could favor a model even when its error increased on the unexposed user. Reliable local guidance in future sEMG benchmarks requires keeping a strictly user- and stage-disjoint holdout untouched throughout all training phases, reporting equal-weight subject averages alongside pooled scores, and gating model promotion on worst-user and worst-stage guardrails rather than pooled averages alone.

\begin{finding}
Window-level pose offsets dominate stateless sEMG-to-pose MSE (65.01\%, mostly within-placement scatter). Because multi-source training created a 14/15 user overlap in \texttt{Val-User}$^*$, pooled local gains did not directly measure unseen-user generalization---explaining the $+5.32^\circ$ gap to the unseen-user, unseen-stage \texttt{Sealed} test set.
\end{finding}

\section{Conclusion}
\label{sec:conclusion}

Across 2278 controlled experiments executed with our human-governed RSI harness, we mapped key design choices for stateless 5-second wrist sEMG-to-pose decoding. Combining user-diverse multi-source training, discrete spectral-prototype pretraining, width-scaled backbones with active circular-ring and covariance features, out-of-fold distillation paired with ground-truth-only diversity, and guardrail-checked trimmed ensembling yielded \texttt{ENS12}---a 12-network, 732.12M-parameter ensemble reaching $9.098^\circ$ pooled \texttt{Val-User}$^*$ MAE and $14.42^\circ$ subject-averaged MAE (30 of 162) on the private \texttt{Sealed} test set.

Equally instructive are the structural limits exposed by our analysis: window-level pose offsets account for 65.01\% of \texttt{ENS12}'s MSE, and a 14/15 user overlap in \texttt{Val-User}$^*$ masked cross-user regressions behind the $+5.32^\circ$ local-to-sealed gap. These ﬁndings highlight two priorities for future sEMG benchmarks: \textbf{breaking the offset ceiling through lightweight calibration or stateful context, and enforcing strictly user- and stage-disjoint holdouts whenever automated harnesses guide model selection.}

\bibliographystyle{unsrtnat}
\bibliography{references}






\clearpage
\appendix
\counterwithin{figure}{section}
\section{Glossary of Abbreviations and Notation}
\label{app:glossary}

Table~\ref{tab:app_glossary} summarizes the technical abbreviations, model identifiers, and data-split conventions used throughout the paper.

{\footnotesize
\setlength{\tabcolsep}{4pt}
\begin{xltabular}{\textwidth}{l p{3.6cm} X}
\caption{Reference glossary of abbreviations, precision formats, model symbols, and evaluation split names.}
\label{tab:app_glossary} \\
\toprule
Term / Symbol & Full Name & Plain-Language Description \\
\midrule
\endfirsthead
\multicolumn{3}{l}{\textit{Table~\ref{tab:app_glossary} continued from previous page}} \\
\toprule
Term / Symbol & Full Name & Plain-Language Description \\
\midrule
\endhead
\midrule
\multicolumn{3}{r}{\textit{Continued on next page}} \\
\endfoot
\bottomrule
\endlastfoot
\multicolumn{3}{l}{\textit{Numerical precision \& hardware}} \\
FP64 & 64-bit Floating Point & Double-precision arithmetic used for numerically stable matrix logarithms \\
FP32 & 32-bit Floating Point & Standard single-precision arithmetic used for resampling and blending \\
TF32 & TensorFloat-32 & Tensor-core accelerated mixed precision for fast backbone inference \\
\midrule
\multicolumn{3}{l}{\textit{Signal processing, math \& metrics}} \\
sEMG & Surface Electromyography & Non-invasive measurement of muscle electrical activity at the wrist \\
MAE / MSE & Mean Absolute / Squared Error & Angular joint-prediction error in degrees (and its squared variance form) \\
RMS & Root Mean Square & Feature magnitude metric used to audit side-branch activity ($>5\%$ rule) \\
STFT & Short-Time Fourier Transform & Local time--frequency spectral representation of sEMG windows \\
OAS-SPD & Oracle Approximating Shrinkage--SPD & Regularized symmetric positive-definite spatial covariance matrices \\
OT & Optimal Transport & Distribution-matching sample reweighting method \\
\midrule
\multicolumn{3}{l}{\textit{Training, supervision \& ensembling}} \\
RSI & Recursive Self-Improvement & Iterative human-governed research harness updating profiles and guidance \\
SSL & Self-Supervised Learning & Unlabeled pretraining on masked sEMG envelopes or spectral prototypes \\
KD & Knowledge Distillation & Training a student model against blended ground-truth and teacher targets \\
GT / GT-only & Ground Truth (only) & Supervision using motion-capture joint angles without a teacher model \\
OOF & Out-of-Fold & Predictions generated by a teacher trained strictly without the target user \\
EMA & Exponential Moving Average & Moving-average target or teacher parameter update \\
GRL & Gradient Reversal Layer & Adversarial layer used for user-invariance training \\
SWA & Stochastic Weight Averaging & Parameter / checkpoint averaging across training snapshots (cf.\ Model Soup) \\
$\mathrm{Trim}_1$ & Trimmed Mean (drop 1 min/max) & Per-coordinate average of the middle 5 of 7 core ensemble predictions \\
\midrule
\multicolumn{3}{l}{\textit{Architectures \& model identifiers}} \\
MLP / Conv1D / BiGRU & Multi-Layer Perceptron / 1D Conv / Bi-GRU & Standard feed-forward, temporal convolutional, and bidirectional recurrent layers \\
VQ / MoE / TTT & Vector Quantization / Mixture of Experts / Test-Time Training & Alternative decoding heads evaluated against linear $L_1$ regression \\
CRPS & Continuous Ranked Probability Score & Proper scoring rule for probabilistic distribution regression \\
VICReg & Variance--Invariance--Covariance Reg. & Regularization objective preventing representation collapse in SSL \\
$Y_{HC}$ & History--Covariance Transformer & Short-tuned width-2 EMGFormer with post-projection covariance--history branch \\
$Y_{PHF}$ & Positive-History-Filtered Covariance & Standalone non-Transformer covariance model retained outside $\mathrm{Trim}_1$ \\
\midrule
\multicolumn{3}{l}{\textit{Data splits \& internal protocol phases}} \\
\texttt{Val-User} / \texttt{Val-User}$^*$ & Validation User split (clean / post-exposure) & Held-out user split before vs.\ after \texttt{Val-UserStage} training exposure (14/15 overlap) \\
\texttt{Val-UserStage} & Validation User-Stage slice & Held-out gesture stages from 14 of 15 validation users (admitted in Phase~\texttt{SV}) \\
\texttt{Val-All} / \texttt{Pub} / \texttt{Sealed} & Combined Val / Public Auxiliary / Private Test & Full validation set, public auxiliary corpus, and private unseen-user/stage test set \\
\texttt{W} / \texttt{ST} / \texttt{SV} / \texttt{SV-ens} & Warm-up / Single-source / Multi-source / Ensemble & Sequential internal protocol phases governing data admission and ensembling \\
\end{xltabular}
}

\FloatBarrier
\section{Mathematical Formulations and Evaluation Audit}
\label{app:math}

\subsection{Orthogonal MSE decomposition}
\label{app:mse_decomp}

Let $y_{w,t,j}$ and $\hat{y}_{w,t,j}$ denote the ground-truth and predicted joint angles for 5-second window $w \in \{1,\dots,W\}$, time step $t \in \{1,\dots,T\}$, and joint $j \in \{1,\dots,J\}$, with window-level error $e_{w,t,j} = \hat{y}_{w,t,j} - y_{w,t,j}$. Decomposing each window into its temporal mean $\bar{e}_{w,j} = \frac{1}{T}\sum_{t=1}^T e_{w,t,j}$ and centered dynamic residual $\tilde{e}_{w,t,j} = e_{w,t,j} - \bar{e}_{w,j}$ yields an exact orthogonal partition of mean squared error (MSE):
\begin{equation}
\mathrm{MSE}
= \frac{1}{WTJ}\sum_{w,t,j} e_{w,t,j}^2
= \underbrace{\frac{1}{WJ}\sum_{w,j} \bar{e}_{w,j}^2}_{\mathrm{MSE}_{\text{offset}}}
+ \underbrace{\frac{1}{WTJ}\sum_{w,t,j} \tilde{e}_{w,t,j}^2}_{\mathrm{MSE}_{\text{dyn}}},
\label{eq:mse_orth}
\end{equation}
since $\sum_{t=1}^T \tilde{e}_{w,t,j} = 0$ for every $(w,j)$. On \texttt{Val-User}$^*$, \texttt{ENS12} exhibits $\mathrm{MSE}_{\text{offset}} / \mathrm{MSE} = 65.01\%$ and $\mathrm{MSE}_{\text{dyn}} / \mathrm{MSE} = 34.99\%$ (Section~\ref{sec:error_analysis}).

To isolate placement-level structure, let $p(w)$ denote the wristband placement (session) of window $w$ and $\bar{e}_{p,j}$ the mean offset error across all windows within placement $p$. Applying the same orthogonal identity across placements partitions $\mathrm{MSE}_{\text{offset}}$ into an across-placement bias term ($\mathrm{MSE}_{\text{across}}$, 24.67\% of $\mathrm{MSE}_{\text{offset}}$) and a within-placement offset term ($\mathrm{MSE}_{\text{within}}$, 75.33\% of $\mathrm{MSE}_{\text{offset}}$). Regressing the centered within-placement predicted window means $\bar{\hat{y}}_{w,j} - \bar{\hat{y}}_{p,j}$ onto the true within-placement window means $\bar{y}_{w,j} - \bar{y}_{p,j}$ further separates $\mathrm{MSE}_{\text{within}}$ into systematic amplitude shrinkage toward the resting posture (28.79\%) and orthogonal residual scatter around the true mean posture (71.21\%).

\subsection{Opposite-sign error cancellation under $L_1$ MAE}
\label{app:l1_cancel}

Consider $M$ models with non-negative convex weights $\{w_m\}_{m=1}^M$ satisfying $\sum_{m=1}^M w_m = 1$, producing blended prediction $\hat{y}_{\text{blend}} = \sum_{m=1}^M w_m \hat{y}_m$ and coordinate-wise errors $e_m = \hat{y}_m - y$. At each window, time step, and joint, the $L_1$ error of the blend satisfies
\begin{equation}
\left|\sum_{m=1}^M w_m e_m\right|
= \sum_{m=1}^M w_m |e_m| - c_{w,t,j},
\qquad
c_{w,t,j} = \sum_{m=1}^M w_m |e_m| - \left|\sum_{m=1}^M w_m e_m\right| \ge 0.
\label{eq:l1_pointwise}
\end{equation}
By the triangle inequality, $c_{w,t,j} = 0$ whenever all active member errors share the same sign, and $c_{w,t,j} > 0$ strictly when members make opposite-sign errors at the same coordinate. Averaging over all $(w,t,j)$ gives the identity used in Section~\ref{sec:ensembling}:
\begin{equation}
L_{\text{blend}} = \sum_{m=1}^M w_m L_m - C,
\label{eq:l1_cancel}
\end{equation}
where $L_m$ is the standalone MAE of member $m$ and $C = \frac{1}{WTJ}\sum_{w,t,j} c_{w,t,j} \ge 0$ is the mean opposite-sign cancellation. Adding a weaker standalone member $m'$ improves $L_{\text{blend}}$ if and only if its marginal contribution to $C$ exceeds its standalone deficit relative to the existing blend.

\subsection{Frozen-teacher knowledge distillation objective}
\label{app:kd_loss}

For distilled training runs (Section~\ref{sec:supervision}), a frozen teacher produces target trajectories $\hat{Y}^{\text{T}}$ on the training windows. Let $\Delta\hat{Y}_t = \hat{Y}_{t+1} - \hat{Y}_t$ denote the first-order temporal difference at the 25~ms (40~Hz) output frame rate. The per-window training objective blends ground-truth supervision $Y$ and teacher supervision $\hat{Y}^{\text{T}}$ with weight $w \in [0,1]$ (default $w=0.8$):
\begin{equation}
\mathcal{L}_{\text{KD}}(\hat{Y}, Y, \hat{Y}^{\text{T}})
= (1 - w)\,\mathcal{L}_{\text{pose}}(\hat{Y}, Y)
+ w\,\mathcal{L}_{\text{pose}}(\hat{Y}, \hat{Y}^{\text{T}}),
\label{eq:kd_total}
\end{equation}
where each pose loss term combines joint-angle $L_1$ error with 25~ms velocity $L_1$ error:
\begin{equation}
\mathcal{L}_{\text{pose}}(\hat{Y}, Z)
= \|\hat{Y} - Z\|_1 + \lambda_{\Delta}\,\|\Delta\hat{Y} - \Delta Z\|_1.
\label{eq:kd_pose}
\end{equation}
For user-excluded out-of-fold (OOF) distillation, $\hat{Y}^{\text{T}}$ on any user $u$ is generated strictly by a teacher trained without user $u$.

\subsection{Validation overlap audit and study scope}
\label{app:overlap_audit}

\paragraph{Window filtering and session counts.}
The official preprocessing pipeline discarded recordings shorter than 5.895\,s and divided the remaining recordings into non-overlapping 5\,s windows. A candidate window was discarded if any frame contained an invalid pose, including an all-zero inverse-kinematics solution. This retained 101043 of 197824 candidate windows in Official Train and 3144 of 5137 in \texttt{Pub-UserStage}. Official Train comprised 616 recording sessions. The three public-test splits comprised 594 sessions for \texttt{Pub (stage)}, 78 for \texttt{Pub (user)}, and 76 for \texttt{Pub-UserStage}. Within the official validation set, \texttt{Val-User} contained 8198 retained windows from 56 sessions, and \texttt{Val-UserStage} contained 1956 from 52 sessions.

\paragraph{User and placement overlap.}
We audited overlap by matching each \texttt{Val-User} window against \texttt{Val-UserStage}, using participant ID, recording session, and hand side as the placement key. Of the 8198 \texttt{Val-User} windows, 8186 belonged to one of the 14 participants represented in \texttt{Val-UserStage}, and 7752 (94.56\%) also matched a placement. The two splits shared no identical five-second windows. The remaining 12 windows belonged to User~127, the only \texttt{Val-User} participant absent from all training sources.

\begin{table}[!htbp]
\centering
\caption{Audit of user and placement overlap between \texttt{Val-UserStage} (admitted into training in Phases~\texttt{SV} and \texttt{SV-ens}) and the \texttt{Val-User} evaluation split. For the final submission, local \texttt{Val-User}$^*$ MAE was pooled over windows, whereas the \texttt{Sealed} leaderboard weighted each test participant equally.}
\label{tab:overlap_audit}
\small
\setlength{\tabcolsep}{4pt}
\begin{tabularx}{\textwidth}{l X}
\toprule
Audit metric & Value \\
\midrule
Validation users in \texttt{Val-User} & 15 \\
Validation users exposed via \texttt{Val-UserStage} training & 14 / 15 (93.33\%) \\
\texttt{Val-User} windows with a matching placement & 7,752 / 8,198 (94.56\%) \\
Identical five-second windows shared by the two splits & 0 / 8,198 (0.00\%) \\
Completely unexposed validation subjects & 1 (User~127) \\
Evaluation metric (local vs. Sealed) & Window-pooled vs. equal-weight subject-averaged MAE \\
\bottomrule
\end{tabularx}
\end{table}

\paragraph{Scope note.}
The reported comparisons, ablation tables, and compute totals cover the 18-day campaign. They exclude exploratory runs that team members conducted independently.

\FloatBarrier
\section{Human-Governed RSI Harness and Compute Accounting}
\label{app:harness}

\subsection{Role architecture, shared memory, and evaluator isolation}
\label{app:roles}

Table~\ref{tab:harness_roles} details the separation of responsibilities and write permissions across the human-governed RSI harness (Section~\ref{sec:harness}). By decoupling hypothesis generation (\textit{Leader}, \textit{Proposers}) from pre-dispatch auditing (\textit{Plan Reviewer}), execution (\textit{Executors}, \textit{Analysts}), and post-run attribution (\textit{Result Reviewer}), the harness enforces paired controls before GPU time is spent.

\begin{table}[!htbp]
\centering
\caption{Role boundaries, core responsibilities, and write permissions in the human-governed RSI harness.}
\label{tab:harness_roles}
\small
\setlength{\tabcolsep}{4pt}
\begin{tabularx}{\textwidth}{l X p{3.2cm}}
\toprule
Role & Primary responsibility & Access / Write boundary \\
\midrule
Human researchers & Govern protocol phases, approve major line closures, maintain system boundaries & Full governance; outside automated loop \\
Leader & Set round-level research priorities and allocate exploration budget & Shared memory \& dispatch queue \\
Proposers (parallel) & Draft controlled experiment specs grounded in prior logs and literature & Proposal drafts only \\
Plan Reviewer & Verify paired controls, data-split compliance, and compute caps before launch & Approve / reject proposals \\
Executors & Launch and monitor GPU training and inference jobs across four servers & Training code \& run artifacts \\
Analysts & Run pre- and post-run diagnostics (e.g., RMS activity, offset decomposition) & Read-only logs \& diagnostic scripts \\
Result Reviewer & Audit causal attribution, per-user win counts, and promotion criteria & Promotion recommendations \\
Maintainer & Resolve infrastructure, environment, and hardware faults & System \& job-runner scripts \\
Retrospective & Review recent rounds and revise \texttt{AGENTS.md}, \texttt{knowledge.md}, and skills & Profile \& memory files only \\
\midrule
\textbf{Evaluator (isolated)} & Reload exported checkpoints from disk; score validation splits under zero-gradient, source-free inference & \textbf{No write access} to training code; sole gatekeeper for promotion \\
\bottomrule
\end{tabularx}
\end{table}

Cross-round continuity is maintained through a dual-store shared memory separating domain-general sEMG decoding findings from Track~4 operational rules. Rather than updating LLM weights, the \textit{Retrospective} agent edits role profiles (\texttt{AGENTS.md}), accumulated empirical guidelines (\texttt{knowledge.md}), and reusable skill files after reviewing recent outcomes---propagating operational safeguards such as zero-training prerequisite checks and the 5\% RMS branch-activity threshold (Section~\ref{sec:backbone}).

\subsection{Protocol phases and four-source training schedule}
\label{app:protocol_details}

Human researchers governed four sequential internal protocol phases over the 18-day second-generation campaign:
\begin{itemize}
    \item \textbf{Phase~\texttt{W} (baseline verification):} The second-generation system reproduced the first-generation Official-Train baseline ($11.611^\circ$ pooled \texttt{Val-All} and $11.094^\circ$ pooled \texttt{Val-User}). Promotion used pooled \texttt{Val-All}.
    \item \textbf{Phase~\texttt{ST} (Single-source Train-only):} Official Train only; evaluated on subject-averaged \texttt{Val-User}. Established masked log-envelope SSL, proportional width doubling ($10.698^\circ$ pooled \texttt{Val-User} MAE), and frozen-teacher OOF distillation.
    \item \textbf{Phase~\texttt{SV} (multi-source adaptation):} The protocol admitted \texttt{Pub} and \texttt{Val-UserStage} into training. Checkpoints exposed to \texttt{Val-UserStage} were scored on pooled \texttt{Val-User}$^*$. Width-2 adaptation on Official Train and \texttt{Val-UserStage} reached $10.142^\circ$.
    \item \textbf{Phase~\texttt{SV-ens} (frozen ensembling and inference optimization):} Single-model experiments continued alongside frozen ensembling. The spectral ring model reached $9.870^\circ$, the best standalone score among the submitted members. Under pooled, per-user and per-stage guardrails and a 3600~s single-A100 inference cap, the final ensemble reached $9.098^\circ$ pooled \texttt{Val-User}$^*$.
\end{itemize}

\paragraph{Standard four-source supervised schedule.}
Full four-source supervised runs followed a two-stage initial schedule totaling 236850 steps: 157900 steps on Official Train plus \texttt{Pub} (without \texttt{Val-UserStage}), followed by 78950 low-learning-rate adaptation steps incorporating \texttt{Val-UserStage} (learning rate decaying from $10^{-5}$ to $10^{-6}$). Cosine-restart continuations (Section~\ref{sec:data_mixing}) resumed from the 236850-step checkpoint for an additional 78950 steps (315800 total) with a restarted cosine learning rate ($10^{-4} \to 10^{-5}$) and reduced weight decay ($10^{-3}$).

\subsection{Compute accounting}
\label{app:compute}

Table~\ref{tab:compute_budget} summarizes the compute footprint of the 18-day second-generation campaign across four GPU servers, totaling 2278 executed experiments and approximately 6038 GPU-hours.

\begin{table}[!htbp]
\centering
\caption{Compute accounting for the 18-day second-generation RSI campaign across four GPU servers. Per-phase subtotals can be populated directly from campaign logs.}
\label{tab:compute_budget}
\small
\setlength{\tabcolsep}{4pt}
\begin{tabularx}{\textwidth}{l X r r}
\toprule
Protocol phase & Primary focus & Runs & GPU-hours \\
\midrule
Phase~\texttt{W} & Starting checkpoint verification & 364 & $\approx 1025$ \\
Phase~\texttt{ST} & Train-only SSL, width scaling, \& KD & 464 & $\approx 732$ \\
Phase~\texttt{SV} & Multi-source SSL, priors, \& continuations & 452 & $\approx 2235$ \\
Phase~\texttt{SV-ens} & Ensembling, pruning, \& inference profiling & 928 & $\approx 2046$ \\
\midrule
\textbf{Total (2nd-gen campaign)} & \textbf{18 days across 4 GPU servers} & \textbf{2278} & \textbf{$\approx$ 6038} \\
\bottomrule
\end{tabularx}
\end{table}

\FloatBarrier
\section{Extended Controlled Studies and Negative Results}
\label{app:ablations}

This appendix documents implementation details, diagnostic tables, and negative results supporting the five design questions in Section~\ref{sec:findings}. Every comparison preserves the training-pool and split distinctions (\texttt{Val-User} vs.\ \texttt{Val-User}$^*$) defined in Section~\ref{sec:protocol}.

\subsection{Data mixing, augmentation, and blind calibration negatives}
\label{app:data_neg}

\paragraph{Tonic-posture mixing details.}
Given a frontend feature sequence $H \in \mathbb{R}^{T \times D}$ and target pose trajectory $Y \in \mathbb{R}^{T \times J}$, tonic-posture mixing decomposes each into a window-level tonic mean ($\bar{H}, \bar{Y}$) and a centered dynamic residual ($\tilde{H}, \tilde{Y}$). For each training window, a partner window from a different user outside \texttt{Val-UserStage} is sampled with a similar mean posture, and the tonic components are linearly interpolated ($\bar{H}_{\text{mix}} = (1-\alpha)\bar{H} + \alpha\bar{H}'$, $\bar{Y}_{\text{mix}} = (1-\alpha)\bar{Y} + \alpha\bar{Y}'$) while keeping the original dynamic residual $\tilde{H}, \tilde{Y}$ intact. As noted in Section~\ref{sec:data_mixing}, this yielded $-0.079^\circ$ beyond pure cosine-restart continuation in four-source training ($10.034^\circ \to 9.955^\circ$ \texttt{Val-User}$^*$, improving 11/12 model ancestries), whereas early short screens without \texttt{Val-UserStage} exposure showed no consistent gain on clean \texttt{Val-User}.

Table~\ref{tab:app_data_neg} summarizes the data-side interventions that failed prerequisite checks, tied matched controls, or regressed.

\begin{table}[!htbp]
\centering
\caption{Summary of negative results in data augmentation, sample reweighting, and blind post-hoc calibration.}
\label{tab:app_data_neg}
\small
\setlength{\tabcolsep}{4pt}
\begin{tabularx}{\textwidth}{p{3.6cm} p{2.8cm} X}
\toprule
Intervention & Regime / Split & Observed outcome vs.\ matched control \\
\midrule
Large circular electrode rolls ($\pm 4$, full) & Multi-source (\texttt{Val-User}$^*$) & Degraded accuracy; exceeded realistic wristband shift ($\approx 22.5^\circ$ for $\pm 1$) \\
Time reversal augmentation & Multi-source (\texttt{Val-All}) & Regressed by $+0.872^\circ$; violates causal electromechanical delay \\
Static stage / OT / density-ratio reweighting & Train-only \& multi-source & Failed prerequisite checks or tied matched controls \\
Temporal crop jitter & Multi-source (\texttt{Val-User}$^*$) & Tied matched controls without consistent per-user gain \\
Blind post-hoc offset calibrators (ridge, affine, MLP) & Multi-source (\texttt{Val-User}$^*$) & Tied, regressed, or reversed out of fold (vs.\ oracle offset removal: $10.142^\circ \to 5.106^\circ$) \\
Per-user covariance recoloring & Multi-source (\texttt{Val-User}$^*$) & Tied or degraded accuracy; unstable across placements \\
\bottomrule
\end{tabularx}
\end{table}

\subsection{Pretraining diagnostics and cross-modal transfer details}
\label{app:ssl_diag}

\paragraph{Discrete spectral prototypes.}
Offline K-means codebooks were fitted on local time--channel STFT patches from the unlabeled pretraining pool. In the \textit{direct} formulation, masked patches predict a single cluster index over the full local spectrum; in the \textit{factorized} formulation, each patch is decomposed into normalized spectral shape and log-gain buckets predicted jointly. Both outperformed the two continuous targets in the short screen and log-envelope prediction under full fine-tuning (Section~\ref{sec:ssl}), whereas contextual EMA pretraining required $1.3\text{--}1.6\times$ compute and introduced unstable window-level offsets.

Table~\ref{tab:app_ssl_diag} documents the rank reversal between frozen MLP probes, token effective rank, and full fine-tuning performance, alongside the cross-modal foundation model transfer settings.

\begin{table}[!htbp]
\centering
\caption{Representation diagnostics (frozen MLP probe and token effective rank vs.\ full fine-tuning) and cross-modal transfer summary. All MAE values are in degrees ($^\circ$, lower is better).}
\label{tab:app_ssl_diag}
\small
\setlength{\tabcolsep}{2pt}
\begin{tabular}{@{}llrrr@{}}
\toprule
Pretraining objective / Backbone & Eval regime & Frozen probe & Eff.\ rank & Full FT MAE \\
\midrule
\multicolumn{5}{l}{\textit{In-domain four-source SSL diagnostics (width-2 EMGFormer)}} \\
Masked log-envelope SSL & Full 236.9k (\texttt{Val-User}$^*$) & \textbf{12.915} & 12.0 & 10.476 \\
Direct spectral prototypes & Full 236.9k (\texttt{Val-User}$^*$) & 13.049 & -- & 10.247 \\
Factorized spectral prototypes & Full 236.9k (\texttt{Val-User}$^*$) & 13.215 & -- & \textbf{10.243} \\
Masked log-envelope + VICReg & Short screen (\texttt{Val-User}$^*$) & -- & 218.2 & 11.084 (vs.\ 11.032) \\
\midrule
\multicolumn{5}{l}{\textit{Cross-modal transfer (FP32, Train KD + Val-UserStage; \texttt{Val-User}$^*$)}} \\
REVE-Base (EEG, 73M) & Pretrained / Scratch & -- & -- & 10.520 / 12.706 \\
Zipformer-Large (Speech, 148M) & Pretrained / Scratch & -- & -- & 10.806 / 10.970 \\
WavLM-Large (Speech, 312M) & Pretrained / Scratch & -- & -- & 11.024 / 14.314 \\
LaBraM-Huge (EEG, 372M) & Pretrained (46~h cap) & -- & -- & Exceeded compute cap \\
\bottomrule
\end{tabular}
\end{table}

\subsection{Spatial covariance features, 5\% RMS audit, and architecture negatives}
\label{app:arch_neg}

\paragraph{OAS-SPD spatial covariance and positive-activity history.}
For each 25~ms output frame (300~ms sliding window), we compute Oracle Approximating Shrinkage (OAS)~\citep{chen2010shrinkage} $16 \times 16$ spatial covariance matrices across five sEMG frequency bands in FP64, project each symmetric positive-definite (SPD) matrix into the tangent space via the matrix logarithm~\citep{barachant2012multiclass}, and vectorize the upper triangle ($5 \times \frac{16 \times 17}{2} = 680$ dimensions per frame). Bidirectional exponential positive-activity history filters summarize slow tonic activation envelopes alongside the covariance stream.

Table~\ref{tab:app_rms_audit} reports the branch-activity audit that established our 5\% main-path RMS threshold, together with alternative backbones and prediction heads that did not beat matched EMGFormer controls.

\begin{table}[!htbp]
\centering
\caption{Branch-activity audit (main-path RMS ratio and branch-off shift) and negative architectural explorations on 5-second sEMG-to-pose regression.}
\label{tab:app_rms_audit}
\small
\setlength{\tabcolsep}{4pt}
\begin{tabularx}{\textwidth}{p{3.6cm} p{2.4cm} X}
\toprule
Module / Architecture & RMS / Shift & Outcome vs.\ matched EMGFormer control \\
\midrule
\multicolumn{3}{l}{\textit{Side-branch activity audit}} \\
Zero-init circular ring side branch & $2.60\text{--}2.64\%$ / $<0.001^\circ$ & Silent failure; electrode adjacency untested until moved into main path ($10.983^\circ$ vs.\ $11.122^\circ$) \\
Post-projection covariance--history branch & $29.07\%$ / active & Improved \texttt{Val-User}$^*$ from $10.049^\circ$ to $9.932^\circ$ (83\% from covariance, 17\% from history) \\
\midrule
\multicolumn{3}{l}{\textit{Alternative backbones and prediction heads (negative results)}} \\
Pure-covariance BiGRU (no raw waveform) & -- & Regressed to $11.826^\circ$ vs.\ $10.617^\circ$ scratch native \texttt{Val-User}$^*$ (300~ms pooling loses burst timing) \\
Conformer, TF-Locoformer, MossFormer2, BS-RoFormer & -- & No consistent 5-second MAE gain over width-2 EMGFormer \\
Pose-feedback TDS--LSTM & -- & Trailed matched Transformer controls \\
Iterative denoising, VQ, CRPS, MoE/TTT heads & -- & Tied or regressed vs.\ standard linear $L_1$ pose head \\
\bottomrule
\end{tabularx}
\end{table}

\subsection{Supervision and ensembling negative results}
\label{app:sup_ens_neg}

Table~\ref{tab:app_sup_ens_neg} consolidates the negative results from supervision objectives, domain-invariance regularization, parameter averaging, and learned stacking (Sections~\ref{sec:supervision} and \ref{sec:ensembling}).

\begin{table}[!htbp]
\centering
\caption{Summary of negative results in supervision losses, invariance objectives, and ensemble combination.}
\label{tab:app_sup_ens_neg}
\small
\setlength{\tabcolsep}{4pt}
\begin{tabularx}{\textwidth}{p{3.6cm} p{2.4cm} X}
\toprule
Method & Eval split & Observed outcome vs.\ matched control \\
\midrule
1D Wasserstein-1, segment-mean $L_1$, HL-Gauss, inter-finger losses & \texttt{Val-User} / \texttt{Val-User}$^*$ & Tied or degraded overall MAE (nearly half of target angles lie in $0^\circ\text{--}30^\circ$) \\
Conditional user-adversarial training (GRL) & \texttt{Val-User}$^*$ & Suffered gradient collapse; regressed by $+0.701^\circ\text{--}+1.048^\circ$ \\
Cross-user gradient alignment & \texttt{Val-User}$^*$ & Tied random pairing \\
Model Soup / SWA (5-seed \& 10-snapshot) & \texttt{Val-User} / \texttt{Val-User}$^*$ & Blunted dynamic waveforms; trailed prediction averaging by $+0.039^\circ\text{--}+0.150^\circ$ / $+0.011^\circ$ \\
Static gating (without shared OOF) & Train $\to$ \texttt{Val-User}$^*$ & Improved Train holdout ($-0.124^\circ$) but flipped to $+0.005^\circ$ on \texttt{Val-User}$^*$ (baseline $9.403^\circ$) \\
Neural stacking gates (MLP, Conv1D) & \texttt{Val-User}$^*$ & Tied fixed convex weights \\
Adding frozen NeuroRVQ ($11.985^\circ$ \texttt{Val-User}) & \texttt{Val-User}$^*$ & Degraded ensemble by $+0.005^\circ\text{--}+0.200^\circ$ (standalone deficit outweighed cancellation) \\
\bottomrule
\end{tabularx}
\end{table}

\FloatBarrier
\section{ENS12 Complete Roster, Ablations, and Inference}
\label{app:ens12}

\subsection{Complete 12-model roster}
\label{app:ens12_roster}

Table~\ref{tab:app_roster} lists the 12 frozen networks in \texttt{ENS12} (732.12M total parameters) by prediction group and model variant. Figure~\ref{fig:pathway} traces their experimental origins and shows the four group weights in Eq.~\eqref{eq:ens12}. The ensemble combines 11 width-doubled EMGFormer variants (65.16M base parameters before branch additions) with 1 standalone non-Transformer covariance model ($Y_{PHF}$). All 12 members were trained with the multi-source exposure permitted from Phase~\texttt{SV} (including \texttt{Val-UserStage}), so standalone validation scores are reported strictly on \texttt{Val-User}$^*$.

\begin{table}[!htbp]
\centering
\caption{Complete member roster of \texttt{ENS12} (732.12M total parameters).
Group weights follow Eq.~(\ref{eq:ens12}).
Standalone scores are window-pooled \texttt{Val-User}$^*$ MAE
($^\circ$, lower is better).}
\label{tab:app_roster}
\small
\setlength{\tabcolsep}{4pt}
\resizebox{\textwidth}{!}{%
\begin{tabular}{rllllrr}
\toprule
\# & Group (Weight) & Member variant & Pretraining / Init & Supervision
   & Params (M) & \texttt{Val-User}$^*$ \\
\midrule
1 & $\mathcal{P}_-$ ($45/64$, $\mathrm{Trim}_1$)
  & Factorized ring & 4-src factorized SSL + feature distillation
  & Multi-src + tonic mix & 63.78 & \textbf{9.870} \\
2 & $\mathcal{P}_-$ ($45/64$, $\mathrm{Trim}_1$)
  & Direct ring & 4-src direct SSL + feature distillation
  & Multi-src + tonic mix & 63.78 & 9.920 \\
3 & $\mathcal{P}_-$ ($45/64$, $\mathrm{Trim}_1$)
  & Native stem & 4-src factorized SSL
  & Multi-src + tonic mix & 65.16 & 9.914 \\
4 & $\mathcal{P}_-$ ($45/64$, $\mathrm{Trim}_1$)
  & Kinematic head & 4-src direct SSL
  & Multi-src + tonic mix & 65.37 & 10.019 \\
5 & $\mathcal{P}_-$ ($45/64$, $\mathrm{Trim}_1$)
  & Covariance--tonic & Envelope SSL
  & Multi-src + tonic mix & 67.37 & 10.080 \\
6 & $\mathcal{P}_-$ ($45/64$, $\mathrm{Trim}_1$)
  & Bures ring & Envelope SSL
  & Multi-src + tonic mix & 63.78 & 10.109 \\
7 & $\mathcal{P}_-$ ($45/64$, $\mathrm{Trim}_1$)
  & Cross-session swap & 4-src direct SSL
  & Multi-src + session swap & 65.16 & 10.047 \\
\midrule
8 & $\overline{Y}_{\text{label}}$ ($15/128$, mean)
  & True-ring side branch & Envelope SSL
  & Label-only (GT) & 65.30 & 10.017 \\
9 & $\overline{Y}_{\text{label}}$ ($15/128$, mean)
  & Native stem & Envelope SSL
  & Label-only (GT) & 65.16 & 10.041 \\
10 & $\overline{Y}_{\text{label}}$ ($15/128$, mean)
   & Shuffled-ring side branch & Envelope SSL
   & Label-only (GT) & 65.30 & 10.075 \\
\midrule
11 & $Y_{HC}$ ($15/128$, single)
   & Covariance--history Transformer & Envelope SSL
   & Pose distillation (KD) & 67.37 & 9.932 \\
12 & $Y_{PHF}$ ($1/16$, single)
   & Non-Transformer covariance model & Scratch (OAS-SPD + PHF)
   & Pose distillation (KD) & 14.58 & 10.963 \\
\midrule
\multicolumn{5}{l}{\textbf{ENS12 (12 frozen models, Eq.~(\ref{eq:ens12}))}}
  & \textbf{732.12} & \textbf{9.098} \\
\bottomrule
\end{tabular}%
}
\end{table}

\begin{figure}[!htbp]
  \centering
  \includegraphics[width=0.95\linewidth]{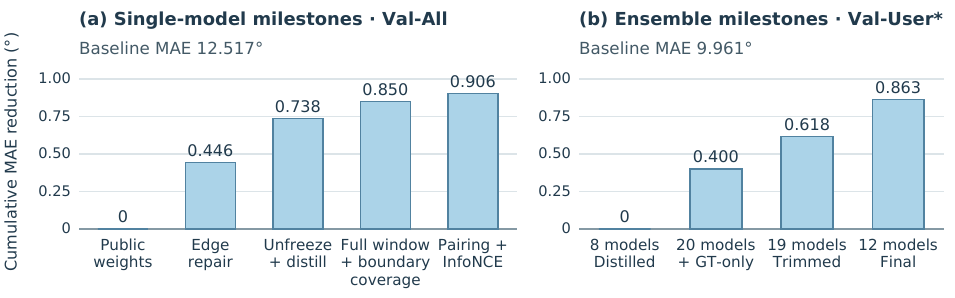}
  \caption{Validation milestones in single-model and ensemble development. Bars show cumulative reductions in window-pooled angular MAE relative to the first checkpoint in each panel. (a)~Single models on \texttt{Val-All}, starting from the public EMGFormer-L checkpoint ($12.517^\circ$). (b)~Ensembles on \texttt{Val-User}$^*$, starting from the eight-model distilled ensemble ($9.961^\circ$).}
  \label{fig:ens_breakdown}
\end{figure}

\subsection{Aggregation, leave-one-out, and pruning ablations}
\label{app:ens12_ablations}

Table~\ref{tab:app_ens_ablations} reports the aggregation comparison on the final \texttt{ENS12} roster and two earlier pruning experiments. Replacing $\mathrm{Trim}_1$ with a plain mean on the seven-member core, with all 12 members and group weights held fixed, increased pooled \texttt{Val-User}$^*$ MAE by $0.014^\circ$ and MAE on \texttt{FingerAbductionSeries} by $0.055^\circ$ (\texttt{exp-1721} vs.\ \texttt{exp-1714}).

In an earlier leave-one-out comparison, removing $Y_{\mathrm{PHF}}$ from a 19-model ensemble reduced pooled MAE by $0.002^\circ$ but increased MAE on two gesture stages by $0.054^\circ$ and $0.053^\circ$ (\texttt{exp-1621} vs.\ \texttt{exp-1608}). Both increases exceeded the $0.05^\circ$ per-stage tolerance, supporting retention of the covariance model. In a separate 16-to-12 pruning experiment, pooled MAE improved by $0.007^\circ$, but MAE on unexposed User~127 increased by $0.096^\circ$ (\texttt{exp-1661} vs.\ \texttt{exp-1655}), so the candidate was rejected.

\begin{table}[!htbp]
\centering
\caption{Final ensemble selection, core aggregation, and pruning ablations.
Scores are window-pooled \texttt{Val-User}$^*$ MAE in degrees.
Each $\Delta$ is the candidate score minus its listed reference,
computed before rounding. Negative values indicate improvement.}
\label{tab:app_ens_ablations}
\small
\setlength{\tabcolsep}{3.5pt}
\begin{tabularx}{\textwidth}{@{}p{2.9cm} p{2.5cm} r r X@{}}
\toprule
Candidate & Reference & MAE ($^\circ$) & $\Delta$ ($^\circ$)
  & Selection or slice-level outcome \\
\midrule
\textbf{ENS12}, $\mathrm{Trim}_1$ core (\texttt{exp-1714})
  & Previous 12-model blend (\texttt{exp-1693}, 9.107)
  & \textbf{9.098} & $-0.008$
  & Selected final submission. \\
Plain mean on the 7-member core (\texttt{exp-1721})
  & Same 12 members, $\mathrm{Trim}_1$ (\texttt{exp-1714}, 9.098)
  & 9.113 & $+0.014$
  & $+0.055^\circ$ on
    \texttt{Finger\allowbreak Abduction\allowbreak Series}. \\
\midrule
Drop $Y_{\mathrm{PHF}}$ (18 models, \texttt{exp-1621})
  & Earlier 19-model blend (\texttt{exp-1608}, 9.192)
  & 9.190 & $-0.002$
  & $+0.054^\circ$ on
    \texttt{HandOverHand\allowbreak AllFinger\allowbreak Pinches\allowbreak
    ThumbSwipe\allowbreak ThumbRotate} and $+0.053^\circ$ on
    \texttt{PlayBlocksChess}. \\
Prune to 12 models (\texttt{exp-1661})
  & Earlier 16-model blend (\texttt{exp-1655}, 9.149)
  & 9.143 & $-0.007$
  & Rejected after MAE increased by $0.096^\circ$ on unexposed User~127. \\
\bottomrule
\end{tabularx}
\end{table}

\subsection{Inference engineering and latency profiling}
\label{app:inference}

Track~4 imposed a 3600\,s wall-clock limit for inference on a single A100. For runtime projections, we used a workload of 40021 five-second windows, corresponding to the combined size of the three public-test splits in Table~1. The size of the private \texttt{Sealed} scoring set was undisclosed. Naive sequential evaluation of 12 networks---three of which compute five-band FP64 OAS-SPD tangent-space covariance features---would waste substantial compute on redundant front-end matrix logarithms. We applied two inference optimizations:
\begin{enumerate}
    \item \textbf{Shared FP64 covariance front end:} Because all three covariance-bearing members (the core covariance--tonic model, $Y_{HC}$, and $Y_{PHF}$) consume identical 680D OAS-SPD tangent features, we hoisted the FP64 covariance computation into a single shared pass per batch and broadcast the resulting tensor to all three models.
    \item \textbf{Mixed-precision backbone with FP32 aggregation:} All 12 network backbones execute in TF32 on Ampere/Blackwell tensor cores, while temporal resampling and coordinate-wise $\mathrm{Trim}_1$ blending remain in FP32 to prevent numerical drift.
\end{enumerate}

The optimized 12-model ensemble processed the 10,154 \texttt{Val-All} windows in 105.07\,s on an RTX~5090. Separate paired batch-64 benchmarks projected RTX~5090 runtimes of 808.6\,s for the unshared FP32 pipeline and 396.25\,s for the shared TF32 pipeline over 40021 windows ($2.04\times$ speedup). For the same workload on a single A100, a kernel-based projection gave 576--830\,s and a uniform-slowdown model gave 1072--1389\,s, both including 200\,s for I/O. Both estimates fell within the competition budget; end-to-end A100 runtime was not measured.

\begin{table}[!htbp]
\centering
\caption{Inference latency profiling for \texttt{ENS12} before and after front-end hoisting and TF32 backbone execution.}
\label{tab:app_inference}
\small
\setlength{\tabcolsep}{3pt}
\begin{tabular}{@{}llrr@{}}
\toprule
Inference configuration & Precision (Front end / Backbone / Blend) & \texttt{Val-All} time (RTX~5090) & Speedup \\
\midrule
Naive 12-model sequential & FP64 (per-model) / FP32 / FP32 & $\approx 214.3\text{~s}$ & $1.00\times$ \\
\textbf{Optimized \texttt{ENS12} pipeline} & \textbf{Shared FP64 / TF32 / FP32} & \textbf{105.07~s} & \textbf{$2.04\times$} \\
\bottomrule
\end{tabular}
\end{table}

\FloatBarrier
\section{Per-User and Per-Stage Error Diagnostics}
\label{app:error}

\subsection{Per-user error distribution and the User~127 diagnostic}
\label{app:per_user}

As audited in Appendix~\ref{app:overlap_audit}, admitting \texttt{Val-UserStage} into Phase~\texttt{SV} multi-source training exposed models to 14 of the 15 validation subjects (94.56\% placement match), leaving User~127 as the sole completely unexposed validation subject. Table~\ref{tab:app_per_user} contrasts the per-user error distribution across exposed and unexposed subjects for our Official-Train starting model, best single multi-source member, and \texttt{ENS12}. While multi-source adaptation and ensembling drove large reductions across the 14 exposed users---lowering window-pooled MAE from $11.094^\circ$ (\texttt{Val-User}) to $9.098^\circ$ (\texttt{Val-User}$^*$)---User~127 rebounded by $+0.293^\circ$ relative to clean Official-Train baselines and proved highly sensitive to aggressive pruning ($+0.096^\circ$ regression under the rejected 12-model prune in Table~\ref{tab:app_ens_ablations}).

\begin{table}[!htbp]
\centering
\caption{Per-user MAE ($^\circ$, lower is better) comparing exposed validation subjects (14/15) against the sole unexposed subject (User~127), alongside window-pooled and equal-weight subject-averaged aggregations.}
\label{tab:app_per_user}
\small
\setlength{\tabcolsep}{4pt}
\begin{tabular}{lrrr}
\toprule
Subject slice / Aggregation & Starting model & Best single member & \textbf{ENS12} \\
 & (Official Train) & (Spectral ring) & (12-model) \\
\midrule
Exposed subjects (14/15) --- mean &  11.255 & 8784 & 9.328 \\
Exposed subjects (14/15) --- median & 11.009 & 8.531 & 9.285 \\
Exposed subjects (14/15) --- worst user & 13.256 (S27) & 12.426 (S57) & 11.690 (S57) \\
\textbf{Unexposed subject (User~127)} & 14.845 & 14.282 & 14.528 \\
\midrule
Window-pooled \texttt{Val-User} / \texttt{Val-User}$^*$ & 11.094 & 9.870$^*$ & \textbf{9.098}$^*$ \\
Equal-weight subject-averaged (15 users) & 11.494 & 8.984 & 9.674 \\
\bottomrule
\end{tabular}
\end{table}

\subsection{Per-stage error breakdown and heterogeneous protection}
\label{app:per_stage}

Window-pooled averages also obscure sharp performance differences across gesture stages, particularly on fine-grained or high-articulation movements. Table~\ref{tab:app_per_stage} reports stage-specific changes from two ensemble comparisons. On the final 12-model roster, replacing $\mathrm{Trim}_1$ with a plain mean increased MAE on \texttt{FingerAbductionSeries} by $0.055^\circ$. In the earlier 19 model ensemble, removing $Y_{\mathrm{PHF}}$ increased MAE by $0.054^\circ$ on the thumb-swipe and rotation stage and by $0.053^\circ$ on \texttt{PlayBlocksChess}, even though pooled MAE improved slightly.

\begin{table}[!htbp]
\centering
\caption{Stage-specific changes in MAE for plain averaging on the final 12-model roster (\texttt{exp-1721} vs.\ \texttt{exp-1714}) and removal of $Y_{\mathrm{PHF}}$ from an earlier 19-model ensemble (\texttt{exp-1621} vs.\ \texttt{exp-1608}). Positive values indicate higher error relative to the corresponding reference.}
\label{tab:app_per_stage}

\begin{minipage}{\linewidth}
\small
\setlength{\tabcolsep}{6pt}
\renewcommand{\arraystretch}{1.15}
\begin{tabularx}{\linewidth}{@{}>{\raggedright\arraybackslash}Xrr@{}}
\toprule
& \multicolumn{2}{c}{$\Delta$MAE ($^\circ$)} \\
\cmidrule(l){2-3}
Evaluation slice
  & \shortstack[r]{Plain mean\\(final 12 models)}
  & \shortstack[r]{Drop $Y_{\mathrm{PHF}}$\\(19 to 18 models)} \\
\midrule
Finger abduction series
  & $\mathbf{+0.0554}$ & --- \\
Wrist flexion and abduction
  & $+0.0334$ & --- \\
Hand-over-hand all-finger pinches with thumb swipe and rotation
  & --- & $\mathbf{+0.0538}$ \\
Play blocks and chess
  & --- & $\mathbf{+0.0535}$ \\
\midrule
Pooled \texttt{Val-User}$^*$
  & $\mathbf{+0.0145}$ & $-0.0025$ \\
\bottomrule
\end{tabularx}

\smallskip
{\footnotesize\raggedright
Plain mean replaces $\mathrm{Trim}_1$ in the seven-member core
(\texttt{exp-1721} vs.\ \texttt{exp-1714}).
The $Y_{\mathrm{PHF}}$ ablation uses an earlier ensemble
(\texttt{exp-1621} vs.\ \texttt{exp-1608}).
Bold values exceed the tolerance of $+0.050^\circ$ per stage or
$+0.010^\circ$ pooled. Dashes indicate unreported values.\par}
\end{minipage}
\end{table}

\subsection{Practical validation guardrails for automated exploration}
\label{app:guardrails}

Because high-throughput exploration harnesses rapidly exploit any misalignment between a local validation proxy and the true deployment target (Section~\ref{sec:error_analysis}), we distill four operational guardrails for future wrist sEMG benchmarks:
\begin{enumerate}
    \item \textbf{Strictly disjoint holdouts:} Reserve a validation split that is simultaneously user-disjoint and stage-disjoint from all training, pretraining, and adaptation pools, and prohibit admission of overlapping slices into training across protocol phases.
    \item \textbf{Metric parity with deployment:} Report equal-weight subject-averaged MAE alongside window-pooled MAE at every promotion gate so underrepresented or harder subjects cannot be masked by high-window-count users.
    \item \textbf{Multi-tier promotion guardrails:} Gate every model swap, hyperparameter change, or ensemble prune on worst-user and worst-stage tolerances (e.g., $\le +0.010^\circ$ pooled, $\le +0.05^\circ$ worst user, $\le +0.05^\circ$ worst stage) rather than pooled averages alone.
    \item \textbf{Hard compute and activity gates:} Enforce zero-training prerequisite checks, the 5\% main-path RMS branch-activity threshold (Appendix~\ref{app:arch_neg}), and target hardware latency caps (e.g., 3600~s on a single A100) before promoting candidate architectures into final ensembles.
\end{enumerate}



\end{document}